\documentclass[11pt, a4paper, logo, nonumbering]{dexmal}

\usepackage[authoryear,sort&compress,round]{natbib}
\usepackage{amsmath,amssymb,amsfonts}
\usepackage{booktabs}
\usepackage{graphicx}
\usepackage{multirow}
\usepackage{microtype}
\usepackage{hyperref}
\hypersetup{hidelinks}
\usepackage{xcolor}
\usepackage{xspace}
\usepackage{enumitem}
\usepackage{tikz}
\usetikzlibrary{arrows.meta,calc,positioning,fit,backgrounds}
\usepackage[section]{placeins}

\newcommand{\ark}{DexLoop\xspace}
\newcommand{\arkclient}{DexLoop client\xspace}
\newcommand{\arkserver}{DexLoop server\xspace}
\newcommand{\robotname}{Dexmal Mirror\xspace}
\newcommand{\pizero}{\ensuremath{\pi_{0.5}}\xspace}
\newcommand{\dmzero}{\textsc{DM0.5}\xspace}
\newcommand{\R}{\mathbb{R}}

\title{DexLoop: A Scalable, Generalizable, Asynchronous \mbox{Learning System} for Real-World Robot Post-Training}
\hypersetup{pdftitle={DexLoop: A Scalable, Generalizable, Asynchronous Learning System for Real-World Robot Post-Training},pdfauthor={DexLoop Team, Dexmal}}
\makeatletter
\renewcommand\AB@authnote[1]{}
\renewcommand\AB@affilnote[1]{}
\makeatother
\author{\normalfont\fontsize{13}{16}\selectfont DexLoop Team, Dexmal}
\affil{\normalfont\fontsize{10.5}{13}\selectfont\href{https://dexmal.github.io/dexloop/}{\textcolor{black!65}{Project page: https://dexmal.github.io/dexloop/}}}

\begin{abstract}
Obtaining high-performance, deployable robot policies from real-world interaction remains costly in time, computation, and human effort. We present \ark, an asynchronous edge--cloud infrastructure for efficient real-robot policy post-training. \ark decouples robot execution from cloud-side learning, enabling asynchronous real-world interaction and policy improvement. In single-task evaluations on \robotname robots, policies post-trained with \ark achieve 95.0\% average autonomous success on 10 tasks from RoboChallenge Table30 V2 and 93.1\% across 16 challenging manipulation tasks spanning long-horizon, deformable-object, contact-rich, and open-set scenarios. Moreover, the online HIL workflow reduces end-to-end post-training turnaround by 3.9--8.3$\times$ and operator collection time by 2$\times$ compared with iterative offline SFT + HG-DAgger. System evaluations further demonstrate concurrent operation across 1--16 physical robots and continued cloud training during injected client failures.
\end{abstract}

\begin{document}
\maketitle
\vspace{-3pt}
\enlargethispage{9pt}

\vspace{0.3em}
\noindent\begin{minipage}{\linewidth}
  \centering
  \includegraphics[width=\linewidth]{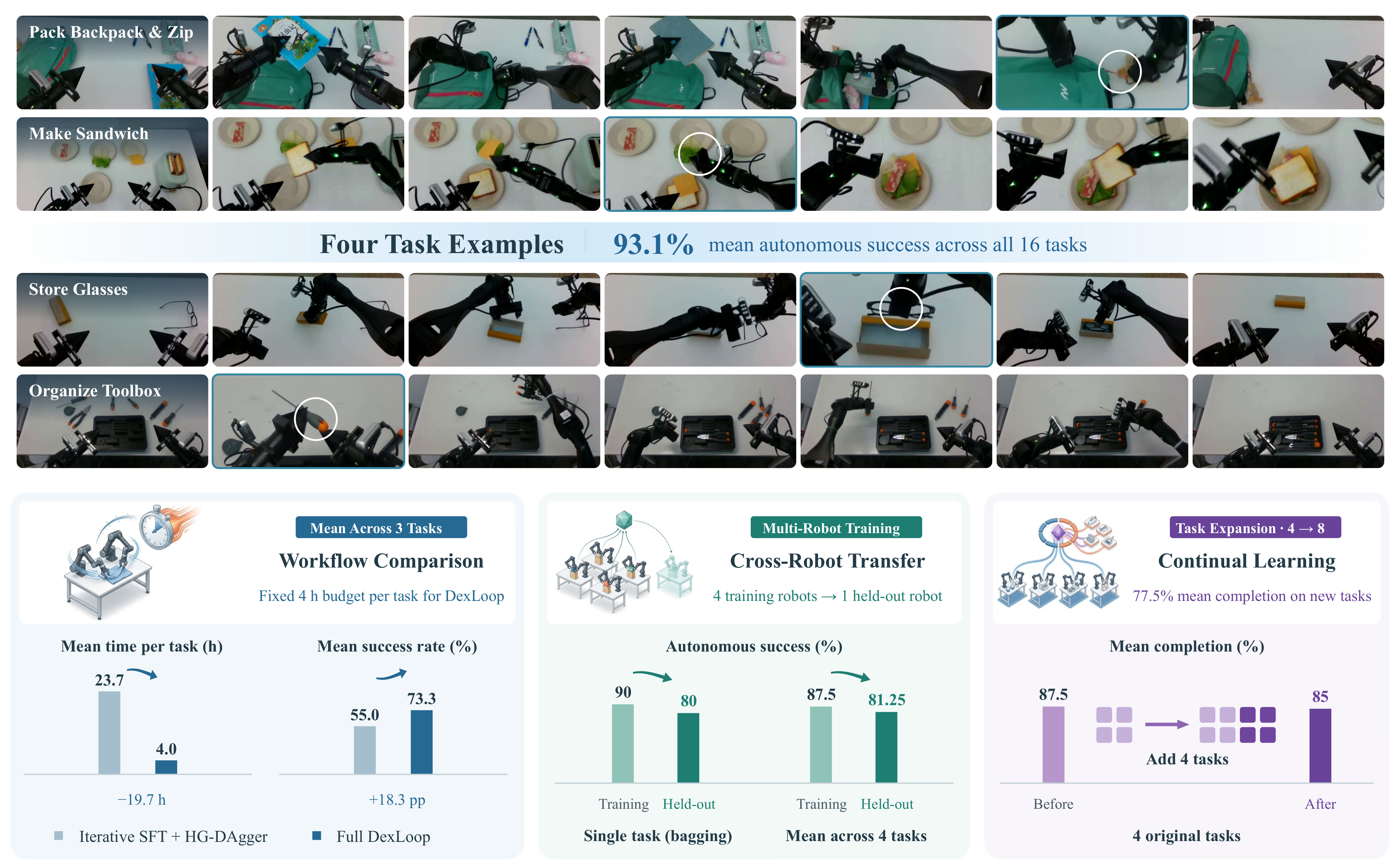}
  \captionof{figure}{\textbf{Overview of \ark.} We show four in-house tasks. Mean success across all 16 tasks (Figure~\ref{fig:task-scenes}) is 93.1\% (Table~\ref{tab:real-world-tasks}). Blue borders mark close-ups and white circles indicate contact points. The plots show workflow results (Table~\ref{tab:workflow-comparison}), cross-robot transfer, and task expansion.}
  \label{fig:ark-overview}
\end{minipage}

\newpage
\tableofcontents
\newpage

\setlength{\parskip}{0.32\baselineskip}
\setlength{\textfloatsep}{11pt plus 3pt minus 2pt}
\setlength{\floatsep}{9pt plus 2pt minus 2pt}
\setlength{\intextsep}{9pt plus 2pt minus 2pt}

\section{Introduction}

\label{sec:intro}

Real-world deployment should be more than the final test of a robot policy; it should be an ongoing source of policy improvement. Every autonomous attempt, failure, and human correction generates actionable experience that can refine future behavior, benefiting not only the robot that produced it but the wider fleet. Yet turning this opportunity into sustained learning remains difficult: physical interaction consumes scarce robot time, human supervision is costly, and conventional collect--train--deploy cycles delay the use of newly acquired experience. These bottlenecks intensify as robots encounter diverse objects and tasks and as deployments expand over time. Scaling real-robot learning therefore requires more than adding robots---it requires infrastructure that efficiently converts distributed physical experience into deployable policies while supporting object-level generalization and continual~task~expansion.

Human-in-the-loop learning methods such as Sirius~\citep{liu2023sirius} and HIL-SERL~\citep{luo2025hilserl} leverage human interventions to improve autonomous robot policies, while Fleet-DAgger~\citep{hoque2023fleetdagger} extends interactive learning to robot fleets. In parallel, USER~\citep{zang2026user}, LWD~\citep{wang2026lwd}, and CEL~\citep{yu2026cel} advance the systems and learning paradigms for online and fleet-scale policy improvement. However, turning real-world deployment into a continuous source of policy improvement across diverse objects, tasks, and fleets remains challenging, motivating dedicated infrastructure that makes this process efficient,~generalizable,~and~scalable.

Building on these advances, we identify three requirements for sustained learning during deployment. First, interaction and learning should proceed concurrently so that newly collected experience can promptly inform policy updates. Second, experience from autonomous execution and human intervention should be organized and shared across robots to support learning across diverse objects and situations. Third, the system should accommodate new tasks and robots while maintaining experience coverage for existing tasks and containing the impact of~local~failures.

We present \ark, an asynchronous infrastructure for real-robot policy post-training. \ark separates local robot control and human intervention from cloud inference, experience management, and distributed policy optimization. This report describes the architecture and evaluates its use in supervised and human-in-the-loop~(HIL)~post-training.

During operation, autonomous execution and human interventions generate experience that is recorded with intervention boundaries and quality annotations for shared replay. Cloud learners update policies from this experience, and cloud inference services activate updated versions at action-chunk boundaries. On each robot, Real-Time Chunking (RTC)~\citep{black2025rtc} coordinates action execution with remote inference to reduce pauses from~inference~latency.

We evaluate \ark using policies post-trained from \dmzero~\citep{dexmal2026dm05} on \robotname robots. These policies achieve 95.0\% average autonomous success across all 10 \robotname tasks in RoboChallenge Table30 V2~\citep{yakefu2025robochallenge} and 93.1\% across the full suite of 16 manipulation tasks. Across three workflow comparisons, online HIL runs take 4.0\,h, compared with 15.5--33.0\,h for iterative offline supervised fine-tuning (SFT) + HG-DAgger, achieving higher autonomous success across all three tasks while reducing operator collection time from 8.0 to 4.0\,h. In a separate bagging experiment, a shared \pizero policy~\citep{intelligence2025pi05} achieves 90\% success across the four training robots and 80\% on a held-out robot. On the four-task benchmark, a shared policy achieves 87.5\% mean success on the training robots and 81.25\% zero-shot success on a held-out robot of the same embodiment. In a separate expansion from four to eight tasks, mean completion on the original tasks falls from 87.5\% to 85\%, while the added tasks average 77.5\%. System experiments demonstrate concurrent operation across 1--16 robots and continued cloud training during injected~client~failures.

In summary, this report makes three contributions:
\begin{enumerate}[leftmargin=*]
  \item \textbf{Asynchronous Edge--Cloud Architecture.} We design and implement \ark to coordinate robot interaction, cloud inference, and distributed policy learning while retaining local control authority on~each~robot.
  \item \textbf{Execution and Experience Coordination.} We integrate control handover, structured experience capture, shared replay, and coordination between local action execution and cloud~policy~updates.
  \item \textbf{Real-World and System Evaluation.} We measure task success, workflow duration, and operator collection time. We evaluate object-level generalization, cross-robot transfer, continual expansion from four to eight tasks, and system behavior under concurrent operation and injected client failures.
\end{enumerate}

\section{System Architecture}
\label{sec:arch}

\ark is a contract-first, embodiment-agnostic post-training infrastructure connecting physical robots (referred to as \emph{agents} throughout this section) with large-scale asynchronous policy training in the cloud. Rather than treating physical execution as an opaque simulation callback inside a training loop, \ark maintains a strict separation between \emph{local hardware authority} on the agent side and \emph{policy computation} in the cloud.

\subsection{System Overview}
\label{sec:arch-overview}

\begin{figure}[!tbp]
  \centering
  \includegraphics[width=\linewidth]{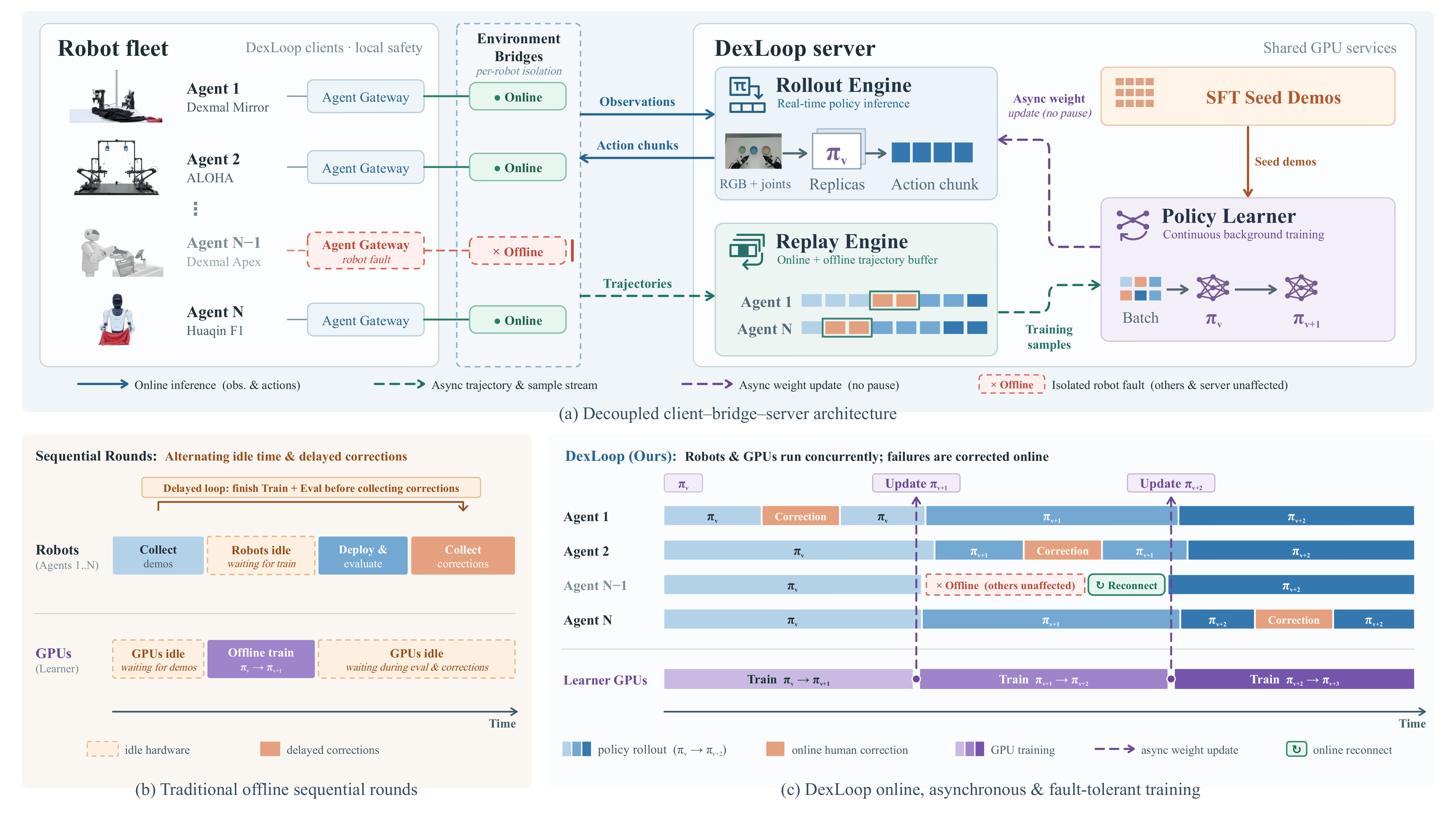}
  \caption{\textbf{System architecture and execution timeline of \ark across $N$ embodied agents.} \textbf{(a) Decoupled client--bridge--server architecture:} embodiment-agnostic robots (each managed locally by an \emph{Agent Gateway}) connect through isolated per-robot \emph{Environment Bridges} to shared cloud GPU services (\arkserver), isolating local robot faults (e.g., Agent~$N{-}1$ offline) while the \emph{Rollout Engine}, \emph{Replay Engine}, and \emph{Policy Learner} (initialized with SFT seed demos) run asynchronously with non-blocking weight updates ($\pi_v \to \pi_{v+1}$). \textbf{(b) Traditional offline sequential rounds:} robots and GPUs alternate between active and idle intervals with delayed corrections. \textbf{(c) \ark online, asynchronous, and fault-tolerant training:} robots and Learner GPUs execute concurrently with online human corrections, seamless version updates, and online reconnection after transient faults.}
  \label{fig:ark-arch}
\end{figure}

\ark is architected as two decoupled runtimes: the agent-side \textbf{\arkclient}, which owns hardware actuation, motion safety, crash-safe journaling, and human-in-the-loop (HIL) takeover; and the cloud-side \textbf{\arkserver}, which orchestrates GPU policy rollouts, asynchronous supervised fine-tuning (SFT), interactive imitation learning, and reinforcement learning (RL) updates, replay management, and weight publication. By allowing physical interaction, data ingestion, and policy updates to overlap without blocking each other, this separation simultaneously supports efficient single-robot closed-loop iteration, heterogeneous multi-robot data aggregation for object-level generalization, and elastic continual multi-task expansion. Figure~\ref{fig:ark-arch} contrasts sequential post-training rounds with \ark's asynchronous fleet-to-cloud workflow across embodiment-agnostic agents, local Agent Gateways, and shared cloud GPU services.

Rather than coupling low-level hardware drivers with distributed training logic, \ark encapsulates its capabilities into four functional modules governed by strict boundary contracts:
\begin{enumerate}[leftmargin=*]
  \item \textbf{Agent Gateway and Local Safety Authority.} All agent-side state management, time-bounded motion authorization, versioned authority control, joint-space safety clamping, and fail-closed persistence are encapsulated inside a single-authority \emph{Agent Gateway}. Cloud workers never command hardware directly; they submit untrusted action proposals that are synchronously validated, version-checked, and projected onto safe physical bounds on the agent host before actuation.
  \item \textbf{Contract-First Bridge and Decoupled Fleet Plane.} Cross-runtime communication is isolated behind a strictly typed, resource-bounded \emph{Bridge} contract---the sole interface visible to the \arkserver---while separating fleet coordination from real-time data flow. A lightweight \emph{Fleet Coordinator} manages agent registration and heartbeat liveness on the control plane, whereas observations, action chunks, and takeover streams travel over direct point-to-point data channels with automatic fault isolation and crash-safe reconnection.
  \item \textbf{Edge Real-Time Execution and HIL Capture.} Latency-critical control loops---including adaptive Real-Time Chunking (RTC)~\citep{black2025rtc} and in-process human-in-the-loop (HIL) intervention---execute locally within the \arkclient. Keeping action-queue pacing, latency compensation, and operator takeover on the agent side insulates physical motion from cloud inference jitter or network stalls and guarantees exact episode and intervention boundary tracking.
  \item \textbf{Cloud Asynchronous Learning and Unified Policy Engine.} On the \arkserver, environment bridges, GPU rollout engines, quality-aware replay buffers, and distributed policy learners run asynchronously on dedicated compute partitions. Updated policy weights are published asynchronously and swapped in only at action-chunk boundaries, keeping physical interaction uninterrupted while training progresses. In addition, a unified raw-action interface keeps physical trajectories model-agnostic, allowing heterogeneous policy families to be swapped on the cloud server without modifying agent-side software.
\end{enumerate}

\paragraph{End-to-End Execution and Takeover Lifecycle.}
During autonomous operation, the \arkclient captures synchronized multi-camera observations and joint state, stamps them with the current control version, and issues a nonblocking request over the duplex inference channel to its paired cloud \emph{Environment Bridge} and GPU \emph{Rollout Engine}. Returned action chunks are blended across network and inference latency by the edge-side Real-Time Chunking (RTC) scheduler, validated against the active authority version, projected through two-stage motion safety bounds, and durably journaled before reaching hardware.

Whenever a human operator intervenes via the local HIL workbench, the Agent Gateway immediately transitions authority out of autonomous control and increments the control-authority version when autonomous execution resumes---invalidating any in-flight cloud proposals from before the takeover. Simultaneously, intervention frames and episode lifecycle boundaries are streamed in strict FIFO order into the cloud \emph{Replay Engine}, while asynchronous \emph{Policy Learners} train on the resulting mixed replay and publish updated weights back to Rollout Engines at action-chunk boundaries.

In the remainder of this section, Section~\ref{sec:arch-edge} details local execution, logging, and HIL authority; Section~\ref{sec:arch-bridge} covers edge--cloud transport, fleet management, and latency-compensating RTC (the transport boundary of the Environment Bridge); and Section~\ref{sec:arch-training} presents the cloud learning pipeline (the upstream dataflow from Bridges to Rollout, Replay, and Learner), policy contract, and quality-conditioned replay.

\subsection{Local Execution and Safety}
\label{sec:arch-edge}

\begin{figure}[!htbp]
  \centering
  \includegraphics[width=\linewidth]{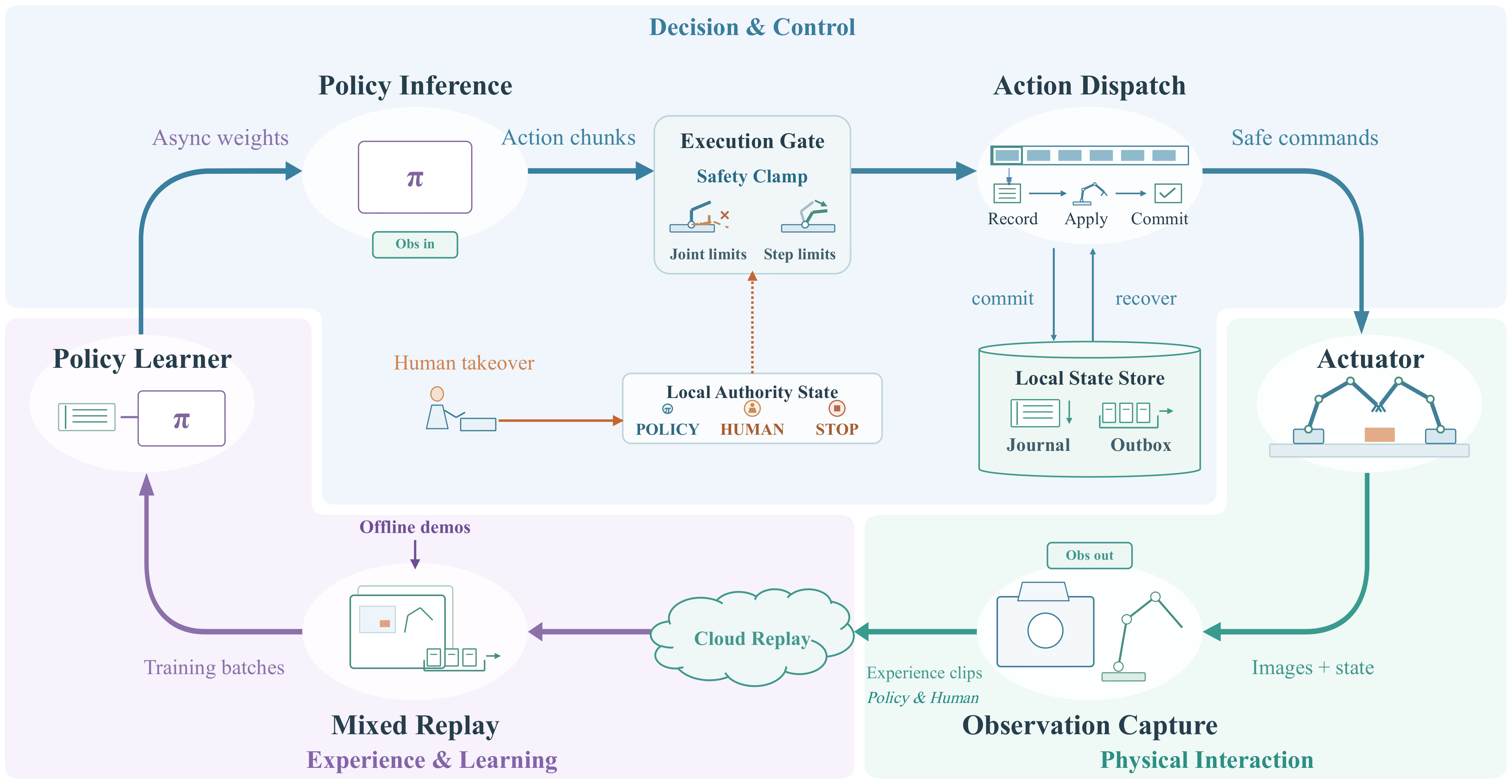}
  \caption{\textbf{Real-time control and asynchronous learning in \ark.} Observations return to policy inference (\emph{Obs out} to \emph{Obs in}). The execution gate checks control authority and enforces joint and step limits (Eq.~\ref{eq:joint-safety}) before dispatch. The journal supports crash recovery. \emph{Cloud Replay} receives separate clips of autonomous execution and human intervention. \emph{Mixed Replay} can combine them with offline demonstrations. The learner publishes new weights asynchronously.}
  \label{fig:local-safety}
\end{figure}

Each physical agent is managed by an independent \arkclient Gateway backed by a dedicated, single-writer local state store and a standardized \emph{Embodiment Adapter} interface. Because the Gateway, safety backstop, and communication protocol are parameterized by the adapter's $D$-DoF state and action schema and named camera set, \ark supports diverse embodiments---from single-arm and dual-arm manipulators to mobile or humanoid platforms---without altering the core control or cloud training stack. Maintaining strict local authority, safety bounds, and explicit takeover boundaries ensures that autonomous trials and human interventions yield clean, usable experience rather than wasted robot or operator effort. Figure~\ref{fig:local-safety} illustrates the complete local admission, safety clamping, durable dispatch, and human takeover pipeline inside the Agent Gateway.

\begin{table}[!htbp]
  \centering
  \footnotesize
  \renewcommand{\arraystretch}{1.08}
  \setlength{\tabcolsep}{4.5pt}
  \caption{Core cross-module data contracts in \ark, explicitly separating requested policy actions ($\mathbf{q}^{\text{raw}}$), safety-clamped commands ($\mathbf{q}^{\text{safe}}$), and observed physical states ($\mathbf{q}^{\text{curr}}$).}
  \label{tab:data-contract}
  \begin{tabularx}{\linewidth}{>{\raggedright\arraybackslash}p{2.6cm} X}
    \toprule
    Contract Object & Required Fields and Operational Semantics \\
    \midrule
    Observation & Capture timestamp, synchronized named camera frames, observed $D$-DoF joint state $\mathbf{q}^{\text{curr}}$, pre-capture version token $\phi_{\text{curr}}$, and validity flag (degraded null observations from an \texttt{OPEN} circuit breaker are marked invalid and excluded from inference and replay). \\
    Action Proposal & Absolute $D$-DoF target chunk $\mathbf{q}^{\text{raw}}_{t:t+H-1}$ in canonical physical joint units, action horizon $H$, echoed version token $\phi_{\text{exp}}$, and policy version. \\
    Execution Record & Durable per-step journal entry recording the requested target $\mathbf{q}^{\text{raw}}$, the safety-clamped applied command $\mathbf{q}^{\text{safe}}$, the post-action observed state $\mathbf{q}^{\text{curr}}$, and the execution lifecycle status for crash recovery. \\
    Replay Sample & Task ID, episode/clip provenance, authority source (\texttt{POLICY} vs.\ \texttt{HUMAN}), clip-level quality grade, synchronized observations, and canonical supervision targets (windows never cross authority transitions or frame gaps). \\
    \bottomrule
  \end{tabularx}
\end{table}

\paragraph{Action Dispatch and Motion Safety.}
Each admitted action follows a journaled dispatch lifecycle: it is durably recorded prior to actuator SDK invocation, committed once execution completes, and paired with its post-action state observation (Table~\ref{tab:data-contract}). Physical commands are represented as an adapter-defined $D$-DoF vector $\mathbf{q} \in \R^D$. Before reaching the actuator SDK, every raw target $\mathbf{q}^{\text{raw}}$ passes through a stateless two-stage, mode-scoped safety projection relative to the observed state $\mathbf{q}^{\text{curr}}$:
\begin{equation}
  \tilde{q}_i = \operatorname{clip}\!\left(q_i^{\text{raw}},\, q_{\min,i},\, q_{\max,i}\right),
  \qquad
  q_i^{\text{safe}} = q_i^{\text{curr}} + \operatorname{clip}\!\left(\tilde{q}_i - q_i^{\text{curr}},\, -\delta_{\max}(m),\, \delta_{\max}(m)\right),
  \label{eq:joint-safety}
\end{equation}
for each degree of freedom $i \in \{1,\dots,D\}$, where Stage~1 applies absolute joint-position limits $[q_{\min,i}, q_{\max,i}]$ and Stage~2 bounds per-step joint deltas by mode-scoped limits $\delta_{\max}(m)$ with $m \in \{\texttt{model}, \texttt{human}\}$ separating autonomous policy execution from human teleoperation. If an observed hardware state ever lies outside $[q_{\min,i}, q_{\max,i}]$, the Gateway halts execution (\texttt{STOP}) rather than issuing an out-of-range command; Eq.~\ref{eq:joint-safety} specifically applies these joint-position and per-step delta bounds. Beyond safety clamping, the Gateway also supports optional policy-only end-effector post-processing (such as debounced gripper thresholding) to suppress actuation jitter without affecting human teleoperation.

\paragraph{Dispatch Management and Execution Logging.}
To guarantee predictable real-time control timing over long-running deployments, every action queue, message frame, and local buffer operates under explicit capacity bounds (e.g., at most 64 queued actions or a 2000\,ms execution horizon) and fails closed by rejecting admission or dispatch on checksum, digest, or lease violations. The local state store decouples the bounded active dispatch queue from historical execution logs, keeping measured software dispatch latency nearly constant across histories of up to 300,000 actions (Appendix~\ref{sec:exp-micro}) while committing every state transition atomically under single-writer exclusivity alongside an append-only event outbox for crash recovery and offline-verifiable audit evidence. If a host crash occurs after an action is journaled or submitted to the actuator SDK but before its outcome commits, the entry is marked uncertain; upon restart, the Gateway initializes in safe \texttt{STOP} authority, re-observes physical joint state, and reconciles unconfirmed entries without blindly replaying hardware commands.

\paragraph{Human Intervention and Control Handover.}
To enable seamless online interactive imitation learning, the Gateway arbitrates three mutually exclusive control states under a single dispatch lock: live \texttt{HUMAN} teleoperation, safe \texttt{HUMAN}-hold (\texttt{STOP}), and autonomous \texttt{POLICY} control. Authority transitions to \texttt{HUMAN} or \texttt{STOP} take effect atomically at the single-step boundary: any action already inside its hardware SDK call runs to completion, after which policy actuation halts immediately, pending policy-queue items and in-flight inference requests are invalidated, and subsequent policy proposals are rejected before reaching hardware. To isolate stale actions across both episode boundaries and within-episode handovers, the Gateway maintains a two-level monotonic version identity: a restart-safe $(\text{instance ID}, \text{episode generation})$ that increments on every new episode, and a within-episode \emph{control version} that increments on every transition from human or held state back into \texttt{POLICY}.

In asynchronous cloud--agent loops, an observation captured just before an operator triggers \texttt{STOP} or takeover can yield an in-flight policy proposal that arrives after autonomous control resumes. \ark eliminates this race via \emph{pre-capture version validation}: the Gateway snapshots the version token $\phi = (\text{instance ID}, \text{generation}, \text{control version})$ \emph{prior to} reading camera frames, attaches $\phi$ to the observation, and requires the resulting action proposal to echo $\phi_{\text{exp}}$. Admission atomically verifies active \texttt{POLICY} authority and $\phi_{\text{exp}} = \phi_{\text{curr}}$ inside the dispatch critical section, rejecting stale proposals before hardware actuation and distinguishing them from live human overrides so the \arkserver never misclassifies stale policy outputs as human demonstrations.

\paragraph{Intervention Workbench and Data Collection.}
The \arkclient hosts an integrated operator workbench (\emph{HIL Workbench}) that provides live multi-camera monitoring, mode switching (\texttt{POLICY}, \texttt{HUMAN}, and \texttt{STOP}), episode lifecycle controls, and trajectory quality annotation. By sharing the Gateway's authority state and multi-camera capture backend---with named physical camera streams decoupled from policy-specific camera slots---the same local interface supports both standalone teleoperation data collection and online HIL post-training without switching runtimes. Web preview streaming and background dataset uploads are isolated from the real-time control loop via bounded backpressure and integrity-verified staging, isolating operator UI traffic and cloud ingestion from the control queue to minimize timing interference.

\subsection{Edge--Cloud Communication}
\label{sec:arch-bridge}

Connecting physical agents to cloud GPU workers requires isolating real-time control loops from network jitter, transient disconnects, and high-bandwidth demonstration uploads so that communication stalls and execution waiting do not erode interaction throughput within a fixed time budget. This subsection covers the transport and fault-isolation responsibilities of the \emph{Environment Bridge}, the dual-channel data plane, and edge-side Real-Time Chunking (RTC), which sits at the edge--cloud boundary to absorb round-trip and cloud inference latency while coordinating with the local Gateway's version-gated action queue.

\paragraph{Environment Bridge and Fleet Management.}
\begingroup\emergencystretch=1em
On the \arkserver, each environment bridge wraps its agent connection in a three-state circuit breaker (\texttt{CLOSED} $\to$ \texttt{OPEN} $\to$ \texttt{HALF\_OPEN}). Consecutive transport failures trip the breaker to \texttt{OPEN}, returning degraded null observations in $<1$\,ms so a powered-off agent or transient network drop never stalls multi-GPU training. Upon reconnection, a sequence-synchronization handshake recovers the last durably journaled action index to prevent idempotency conflicts. Across multi-agent fleets, the Fleet Coordinator maps dynamic agent registrations onto stable elastic slot indices, allowing agents to crash, reboot, or hot-plug into standby slots mid-training---enabling new task workstations to attach dynamically during continual multi-task expansion (e.g., scaling from 4 to 8 tasks) without restarting cloud training.\par\endgroup

\paragraph{Inference and Takeover Streams.}
During online post-training, \ark isolates latency-sensitive inference traffic from high-bandwidth demonstration uploads across two dedicated TCP channels:
\begin{itemize}[leftmargin=*]
  \item \textbf{Duplex Inference Channel.} A persistent bidirectional session carries real-time inference exchanges---the \arkclient sends observations and receives predicted action chunks, alongside lightweight status telemetry and liveness heartbeats. Keeping inference on its own TCP channel avoids head-of-line queuing delays from bulk demonstration uploads on the real-time inference stream. Moreover, because the \arkclient initiates each request on its own control schedule rather than accepting unsolicited remote commands, external callers cannot disrupt the active control loop.
  \item \textbf{Ordered Durable Takeover Stream.} Human intervention trajectories are streamed over a dedicated FIFO pipeline with episode lifecycle markers (begin, complete, abort, and authority transitions) embedded inline alongside the sensor frames. Incoming frames and lifecycle markers are assigned monotonic capture-time sequence numbers prior to asynchronous encoding; encoded records commit to a crash-safe local disk buffer strictly in sequence order, and episode-completion markers wait for all preceding sequence numbers to flush before streaming to the \arkserver, reclaiming local storage only after receiving durable cloud acknowledgments. This sequence-ordered barrier guarantees that episode-completion signals never overtake slow-encoding tail frames.
\end{itemize}

\paragraph{Edge-Side Real-Time Chunking.}
To mitigate stop-and-go pauses between action chunks caused by network round-trip time and cloud policy inference latency, the \arkclient runs a lightweight clean-prefix RTC scheduler locally on the agent host. Let $H$ denote the policy action horizon, $K_{\min}$ the minimum execution steps before replanning, and $d_{\max}$ the policy's maximum trained prefix delay. For each completed inference request $j$, the adaptive delay estimator records $s_j = k_{\text{exec},j} + m$ (accepted control ticks elapsed during the request plus safety margin $m$, default~1), while censored timeouts record $s_j = +\infty$. Over a sliding window of $n$ recent requests (e.g., $W = 300$ for target exhaustion probability $p = 0.01$ at confidence $c = 0.95$), the scheduler computes a one-sided nonparametric binomial tolerance bound~\citep{wilks1941tolerance}:
\begin{equation}
\begin{aligned}
  e^{\star} &= \max\!\left\{\, e \in \{0,\dots,n-1\} \;\middle|\; \Pr\!\big[\mathrm{Binomial}(n, p) \le e\big] \le 1 - c \,\right\}, \\
  d &= \operatorname{clip}\!\left(s_{(n - e^{\star})},\, d_{\min},\, \min(d_{\text{cap}},\, d_{\max}-1)\right),
\end{aligned}
\label{eq:rtc-delay}
\end{equation}
where $s_{(r)}$ denotes the $r$-th order statistic of the window, $d_{\min} \ge 1$ is the minimum committed prefix length, and $d_{\text{cap}}$ is an optional runtime cap. During cold start before $n_{\min} = \lceil \ln(1-c)/\ln(1-p) \rceil$ requests accumulate (e.g., $n < 299$ for $p=0.01, c=0.95$), the set in Eq.~\ref{eq:rtc-delay} is empty and the scheduler falls back to a configured warmup delay $d_{\text{warmup}}$ (or the upper bound $\min(d_{\text{cap}}, d_{\max}-1)$). Note that the nonparametric coverage bound holds pointwise for the unclipped order statistic under stationary, independent request latencies; when $s_{(n-e^\star)}$ exceeds $\min(d_{\text{cap}}, d_{\max}-1)$ (including censored timeouts $s_j = +\infty$), clipping bounds the committed prefix length at the cost of statistical coverage and relies on safe hold if the prefix exhausts.

Dual internal local channels decouple nonblocking per-tick action dispatch from camera reads and the single outstanding cloud inference request, preventing observation I/O from jittering the control loop. Replanning triggers once at least $K_{\min}$ steps of the active chunk have executed; the \arkclient commits the next $d$ queued targets as a clean prefix $\mathbf{a}_{t:t+d-1}$ in canonical unnormalized physical joint space ($\mathbf{q}^{\text{raw}}$). If fewer than $d$ actions remain or the prefix exhausts before the cloud chunk $\hat{\mathbf{a}}_{t:t+H-1}$ arrives, the scheduler issues a safe hold at the observed pose, discards the late reply, and bootstraps a fresh zero-prefix request without relinquishing \texttt{POLICY} authority. Otherwise, it verifies exact prefix equality and authority versions before switching seamlessly at step $t+d$.

\subsection{Asynchronous Learning Infrastructure}
\label{sec:arch-training}

Above the transport boundary, the \arkserver organizes distributed inference, replay ingestion, and gradient updates into decoupled CPU and GPU stages so that physical rollouts never block on training steps, shortening the feedback cycle from newly captured experience to updated policy behavior while balancing cloud inference and training compute.

\paragraph{Bridge--Rollout--Learner Pipeline.}
In the \arkserver, distributed workers are partitioned across dedicated CPU and GPU resources: CPU \emph{Environment Bridges} (forwarding valid agent observations to serving workers and ingesting takeover streams into replay), GPU \emph{Rollout Engines} (serving low-latency policy inference; temporal observation memory resets on episode reset, human takeover, or robot switch), and multi-GPU \emph{Policy Learners} (executing FSDP~\citep{zhao2023fsdp} or DDP gradient steps). Human intervention trajectories---automatically segmented at authority transitions and filtered for static frames---populate a \emph{Mixed Replay Engine} that combines offline seed demonstrations with live online segments under configurable per-task quotas, offline/online source ratios, and recency-weighted sampling windows, preserving balanced coverage across diverse open-set objects while mitigating catastrophic forgetting during continual multi-task learning. Learner rank~0 broadcasts updated parameters via bucketed NCCL transfers, and Rollout Engines swap weights atomically at action-chunk boundaries without interrupting ongoing physical rollouts.

\paragraph{Unified Policy Contract.}
To decouple system infrastructure from specific neural architectures, \ark defines a unified raw-action policy contract supporting diverse model families such as \pizero~\citep{intelligence2025pi05} and \dmzero~\citep{dexmal2026dm05} (Table~\ref{tab:model-families}). Canonical physical trajectories remain model-agnostic in replay, while each policy plugin encapsulates its own observation preprocessing, online normalization bootstrap, timestamp-aligned multi-frame observation history, flow-matching loss~\citep{lipman2023flowmatching} (with RTC prefix masking $0 \le j < d$), and serving optimizations. To sustain low-latency inference for large multi-billion-parameter policies, the Rollout Engine further supports bounded CUDA Graphs and optimized Triton~\citep{tillet2019triton} kernel fusions (e.g., adaptive RMSNorm, gated residual post-norm, and tanh-GeGLU).

\begin{table}[!htbp]
  \centering
  \small
  \setlength{\tabcolsep}{8pt}
  \caption{Representative policy model families and model-side capabilities supported under \ark's unified contract.}
  \label{tab:model-families}
  \begin{tabular}{c c c c c c}
    \toprule
    Policy Family & Parameters & Resolution & Memory & RTC & Quality CFG \\
    \midrule
    \pizero & 3.35B & $224 \times 224$ & \ding{55} & \ding{51} & \ding{51} \\
    \dmzero & 4.49B & $448 \times 448$ & Up to 60\,s & \ding{51} & \ding{51} \\
    \bottomrule
  \end{tabular}
\end{table}

\paragraph{Quality-Conditioned Replay and Guidance.}
Within this learning infrastructure, \ark supports both binary (positive/negative) and four-level clip quality schemas annotated at collection time. During quality-labeled sessions, autonomous (\texttt{POLICY}) and takeover (\texttt{HUMAN}) intervals are automatically segmented into separate clips (\texttt{STOP} intervals are excluded); at episode completion, the operator selects clips and assigns immutable clip-level quality grades before asynchronous upload to the task replay buffer. Consequently, both autonomous rollout clips (including failure clips) and human recovery clips can enter replay with independent grades---for example, inside an overall failed episode, the failing autonomous prefix can be labeled negative/low-quality while a subsequent successful human recovery clip is labeled positive/high-quality.

During SFT, each clip's quality grade is appended as a structured text suffix (\texttt{Quality: <grade>} on a new line after the task prompt) without altering the standard flow-matching loss, while stochastic condition dropout (e.g., 30\%) removes \emph{only} the quality suffix (retaining task instruction, images, state, and action target) to train the unconditional branch. At inference, the policy targets the highest/positive quality grade and applies classifier-free guidance (CFG)~\citep{ho2022cfg} over flow velocities at each Euler denoising step with shared task, image, and state conditioning:
\begin{equation}
  \mathbf{v}_{\text{cfg}} = \mathbf{v}_{\text{uncond}} + \beta \left(\mathbf{v}_{\text{pos}} - \mathbf{v}_{\text{uncond}}\right),
  \label{eq:quality-cfg}
\end{equation}
where $\beta = 0$ recovers unconditional sampling, $\beta = 1$ selects positive-only velocity, and $\beta > 1$ (e.g., $\beta = 2.0$) strengthens quality guidance. During replay sampling, trajectories are filtered by quality metadata before loading sensor payloads, avoiding unnecessary I/O and decoding overhead.

\section{Experiments}
\label{sec:experiments}

We evaluate \ark along four dimensions: single-task performance and learning efficiency (Section~\ref{sec:exp-realworld}), object generalization (Section~\ref{sec:exp-generalization}), continual multi-task learning (Section~\ref{sec:exp-continual}), and system scalability and reliability (Section~\ref{sec:exp-cluster}).

\subsection{Experimental Setup}
\label{sec:exp-setup}

\begin{figure}[!tbp]
  \centering
  \includegraphics[width=\linewidth]{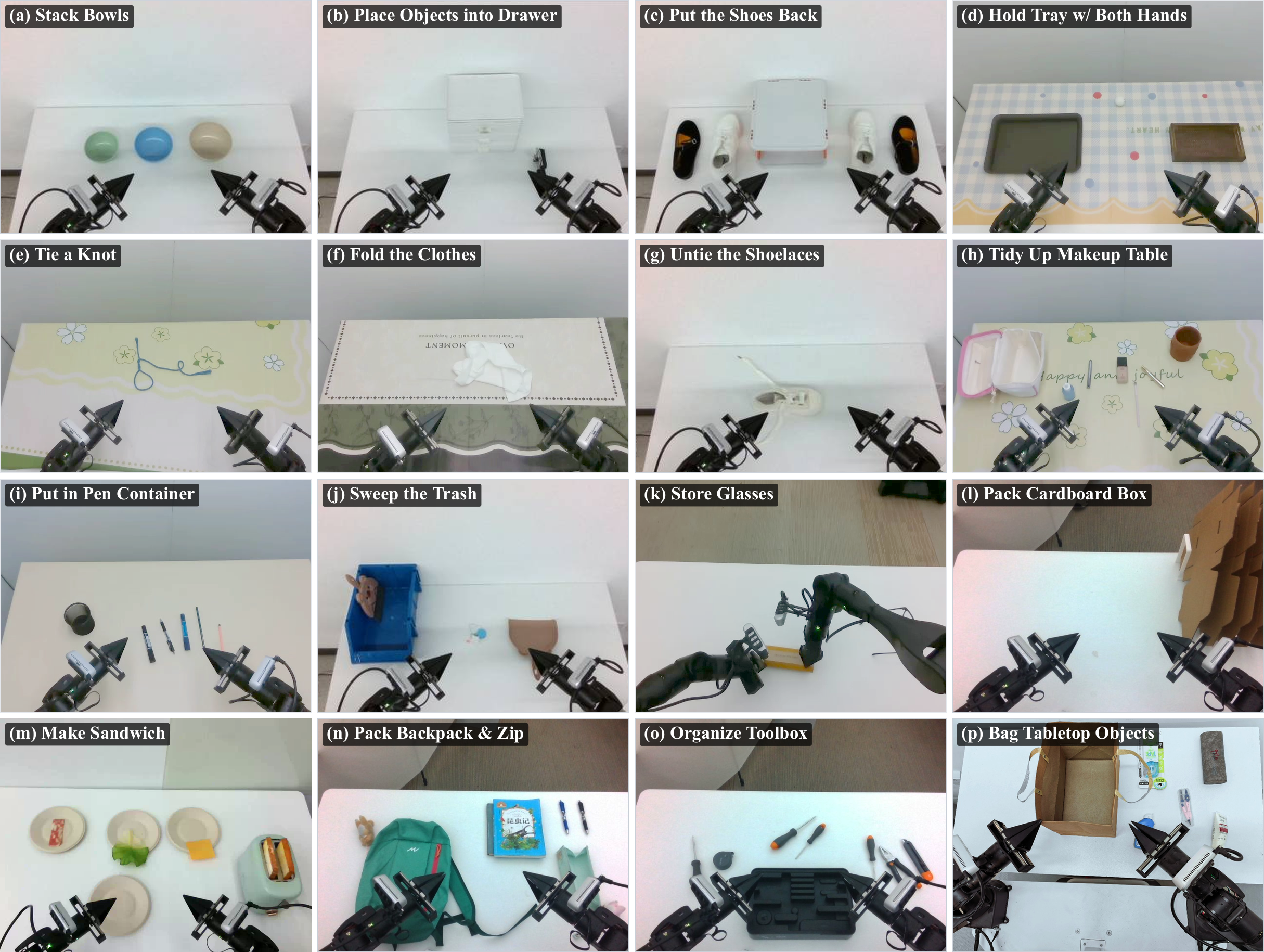}
  \caption{Real-world manipulation scenes across all 16 completed tasks on \robotname, spanning the 10 RoboChallenge Table30 V2 tasks~(a--j) and 6 additional manipulation tasks~(k--p).}
  \label{fig:task-scenes}
\end{figure}

\paragraph{Robot Platforms and Tasks.}
While \ark is embodiment-agnostic, our physical evaluation uses 14-DoF dual-arm \robotname robots equipped with three synchronized RealSense RGB cameras (overhead, left-wrist, and right-wrist views) and leader arms for human-in-the-loop (HIL) teleoperation, deployed across up to 16 physical units. Our evaluation covers 16 manipulation tasks spanning multi-stage sequencing, deformable objects, bimanual contact, and open-set object variation across two suites (Figure~\ref{fig:task-scenes}):
\begin{itemize}[leftmargin=*]
  \item \textbf{RoboChallenge Table30 V2 (10 tasks):} All 10 dual-arm \robotname tasks from the public benchmark~\citep{robochallenge2026table30v2}; official task descriptions and 10-point milestone rubrics are documented in Appendix~\ref{app:tasks}.
  \item \textbf{Additional Manipulation Tasks (6 tasks):} In-house tasks comprising \emph{Store Glasses} (grasp and store eyeglasses into a protective case), \emph{Pack Cardboard Box} (eight-stage box folding, doll insertion, lid closing, and handoff), \emph{Make Sandwich} (two-stage soft-bread toasting and sandwich assembly in a single continuous rollout), \emph{Pack Backpack \& Zip} (seven-stage item insertion followed by dual-zipper closure), \emph{Organize Toolbox} (sort screwdrivers, pliers, and small parts into designated slots inside a toolbox tray), and \emph{Bag Tabletop Objects} (open-set, size-ordered insertion of diverse everyday tabletop objects into a bag).
\end{itemize}

\paragraph{Compute and Deployment Configuration.}
Cloud multi-GPU scaling, worker placement, and fault-tolerance benchmarks run on $8\times$ NVIDIA H200 GPU nodes (two nodes, 16 GPUs total), and standalone \dmzero suffix inference microbenchmarks run on an NVIDIA RTX~4090 (Triton~3.6.0).

\paragraph{Training Regimes and Evaluation Protocol.}
Unless otherwise noted, real-world policies are post-trained from pretrained \dmzero~\citep{dexmal2026dm05} using \ark's online interactive imitation (HIL) or hybrid offline-seed + online-HIL pipeline at 30\,Hz control frequency with static-frame filtering. Unless otherwise stated, each reported policy comes from a single training run and is evaluated in frozen mode (online weight updates disabled) under \emph{zero-intervention} autonomous execution over 20 consecutive rollouts on physical hardware. Initial tabletop object poses are randomized per task specification; autonomous self-recovery is permitted within a fixed per-episode timeout, whereas timeouts, safety halts, or any human assistance count as failures. Success requires full task completion without human intervention.

\subsection{Single-Task Performance and Learning Efficiency}
\label{sec:exp-realworld}

\paragraph{Single-Task Real-World Performance.}
\looseness=-1\emergencystretch=1.5em
Table~\ref{tab:real-world-tasks} summarizes autonomous evaluation results across all 16 completed manipulation tasks on \robotname (visualized in Figure~\ref{fig:task-scenes}). Across all 10 \robotname tasks in the public \textbf{RoboChallenge Table30 V2} benchmark, \ark-trained policies reach a \textbf{95.0\% average success rate} (5 tasks at 100\% and 5 at 90\%). Across all 16 completed tasks, policies achieve a \textbf{93.1\% average success rate}, with 15 of 16 tasks reaching $\ge 90\%$.
\par\looseness=0\emergencystretch=0pt

\begin{table}[!htbp]
  \centering
  \footnotesize
  \renewcommand{\arraystretch}{1.16}
  \setlength{\tabcolsep}{6pt}
  \caption{Single-task manipulation performance on \robotname using \dmzero, evaluated over 20 autonomous rollouts per task. RoboChallenge scores are rescaled to 0--100. Summary rows report unweighted means across tasks.}
  \label{tab:real-world-tasks}
  \begin{tabular*}{\linewidth}{@{\extracolsep{\fill}}l c c r@{}}
    \toprule
    Task & Success Rate (\%) & Mean Score (0--100) & \multicolumn{1}{c@{}}{Post-Training Time (h)} \\
    \midrule
    \multicolumn{4}{@{}l}{\textit{RoboChallenge Table30 V2 (\robotname)}} \\
    Stack Bowls & 100 & 100 & 4.3 \\
    Place Objects into Desk Drawer & 100 & 100 & 6.5 \\
    Put the Shoes Back & 100 & 100 & 7.3 \\
    Hold the Tray with Both Hands & 100 & 100 & 3.4 \\
    Tie a Knot & 100 & 100 & 5.2 \\
    Fold the Clothes & 90 & 92 & 10.3 \\
    Untie the Shoelaces & 90 & 95 & 9.9 \\
    Tidy Up the Makeup Table & 90 & 98 & 5.6 \\
    Put in Pen Container & 90 & 98 & 4.7 \\
    Sweep the Trash & 90 & 95 & 1.5 \\
    \cmidrule(lr){1-4}
    RoboChallenge Average & \textbf{95.0} & \textbf{97.8} & \textbf{5.9} \\
    \midrule
    \multicolumn{4}{@{}l}{\textit{Additional Manipulation Tasks}} \\
    Store Glasses & 95 & 96 & 15.9 \\
    Pack Cardboard Box & 95 & 98 & 23.7 \\
    Make Sandwich & 90 & 96 & 9.9 \\
    Pack Backpack \& Zip & 90 & 90 & 12.1 \\
    Organize Toolbox & 90 & 95 & 15.1 \\
    Bag Tabletop Objects & 80 & 90 & 17.2 \\
    \cmidrule(lr){1-4}
    Additional Tasks Average & \textbf{90.0} & \textbf{94.2} & \textbf{15.7} \\
    \midrule
    \textbf{Overall Average} & \textbf{93.1} & \textbf{96.4} & \textbf{9.5} \\
    \bottomrule
  \end{tabular*}
\end{table}

\FloatBarrier

\paragraph{Workflow Comparison.}
Table~\ref{tab:workflow-comparison} compares offline SFT, iterative SFT + HG-DAgger~\citep{kelly2019hgdagger}, and Full \ark on three tasks with identical \robotname hardware and the same pretrained \dmzero initialization. For this comparison, Full \ark uses edge RTC and quality-aware learning with a fixed online budget of 4.0\,h per task. Data collection and cloud training run concurrently within this budget. Iterative SFT + HG-DAgger takes 15.5--33.0\,h per task, \textbf{3.9--8.3$\times$} as long. Compared with this iterative workflow, Full \ark halves operator collection time from 8.0 to 4.0\,h per task and records final success rates \textbf{10--25 percentage points} higher across the three tasks.

\begin{table}[!htbp]
  \centering
  \footnotesize
  \setlength{\tabcolsep}{2.5pt}
  \caption{Post-training workflows. SR is the final success rate over 20 zero-intervention rollouts (one run per workflow and task). Time spans collection and training, counting overlap once. Collection Time is operator time per task.}
  \label{tab:workflow-comparison}
  \begin{tabular*}{\linewidth}{@{\extracolsep{\fill}}l c cc cc cc@{}}
    \toprule
    & Collection & \multicolumn{2}{c}{\shortstack{Put in Pen\\Container}} & \multicolumn{2}{c}{\shortstack{Hold the Tray\\with Both Hands}} & \multicolumn{2}{c}{\shortstack{Untie the\\Shoelaces}} \\
    \cmidrule(lr){3-4}\cmidrule(lr){5-6}\cmidrule(lr){7-8}
    Workflow & Time (h) & SR (\%) & Time (h) & SR (\%) & Time (h) & SR (\%) & Time (h) \\
    \midrule
    Offline SFT & \textbf{4.0} & 20 & 16.5 & 65 & 11.0 & 15 & 6.5 \\
    Iterative SFT + HG-DAgger & 8.0 & 55 & 33.0 & 80 & 22.5 & 30 & 15.5 \\
    \textbf{Full \ark} & \textbf{4.0} & \textbf{80} & \textbf{4.0} & \textbf{100} & \textbf{4.0} & \textbf{40} & \textbf{4.0} \\
    \bottomrule
  \end{tabular*}
\end{table}
\FloatBarrier

\Needspace{6\baselineskip}
\subsection{Multi-Robot Training and Generalization}
\label{sec:exp-generalization}

\paragraph{Multi-Robot Training and Cross-Robot Transfer.}
The object pool for \emph{Bag Tabletop Objects} comprises 100 everyday items across 10 categories. In each scene, the robot must place the objects in a bag from largest to smallest, adapting its grasp to differences in shape, rigidity, and surface texture. We use \ark to post-train a shared \pizero policy~\citep{intelligence2025pi05} on data from four \robotname robots. Together, they contribute 467 trajectories with 484,291 valid samples (Appendix~\ref{app:collection-statistics}, Table~\ref{tab:bagging-data}). Training takes approximately two days for 100,000 steps with a batch size of 56. The policy achieves \textbf{90\% (9/10)} success across the four data-collection robots. Even without precise alignment of camera positions and orientations across robots, the policy achieves \textbf{80\% (8/10)} success on a held-out robot of the same embodiment.

\paragraph{Object Generalization.}
In separate qualitative trials, we observed successful task completion when familiar objects were repositioned or presented in new combinations. With previously unseen objects, successful grasp recovery did not always lead to task completion. In one trial, the policy grasped a brush after an initial failed attempt but left a hat outside the bag. In another, it failed to pick up a bottle.

\subsection{Continual Multi-Task Learning and Cross-Robot Transfer}
\label{sec:exp-continual}
\label{sec:exp-multirobot}

\begin{figure}[!htbp]
  \centering
  \includegraphics[width=\linewidth]{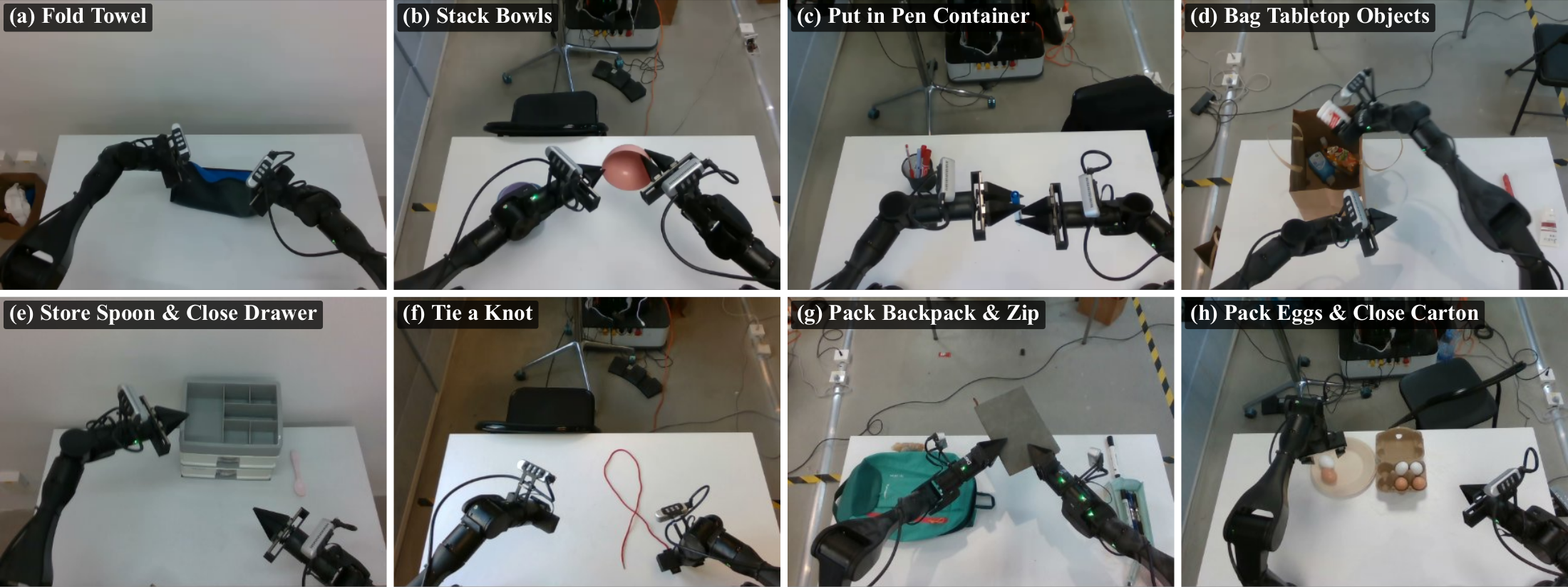}
  \caption{The four original tasks (a)--(d) and the four added tasks (e)--(h).}
  \label{fig:continual-task-scenes}
\end{figure}

\paragraph{Four-Task Training and Cross-Robot Transfer.}
We concurrently train a single \dmzero policy across four \robotname workstations, each assigned a distinct task with a 25\% replay quota. The policy achieves \textbf{87.5\%} mean success on the training robots and \textbf{81.25\%} zero-shot success on a held-out robot of the same embodiment (Table~\ref{tab:multi-robot}).

\noindent\begin{minipage}{\linewidth}
  \centering
  \small
  \captionsetup{type=table}
  \caption{Autonomous success on four tasks. $\Delta$ is cross-robot minus in-place success.}
  \label{tab:multi-robot}
  \begin{tabular*}{\linewidth}{@{\extracolsep{\fill}}l ccc@{}}
    \toprule
    Task & In-place (\%) & Cross-robot (\%) & $\Delta$ (pp) \\
    \midrule
    (a) Fold Towel & 80 & 70 & $-10$ \\
    (b) Stack Bowls & 80 & 75 & $-5$ \\
    (c) Put in Pen Container & 90 & 90 & $0$ \\
    (d) Bag Tabletop Objects & 100 & 90 & $-10$ \\
    \midrule
    \textbf{Mean} & \textbf{87.5} & \textbf{81.25} & $\boldsymbol{-6.25}$ \\
    \bottomrule
  \end{tabular*}
\end{minipage}\par

\Needspace{24\baselineskip}
\paragraph{Expansion from Four to Eight Tasks.}
For the expansion experiment, we train a separate offline baseline for 16,000 steps, sampling the four original tasks uniformly. We then add four tasks (Figure~\ref{fig:continual-task-scenes}) and train offline for 50,000 more steps before continuing online. The original tasks account for 30\% of replay samples and the new tasks for 70\%, with equal sampling within each group. Normalization statistics are computed once on all eight tasks and held fixed. After expansion, mean completion falls from 87.5\% to 85\% on the original tasks and reaches 77.5\% on the new tasks (Table~\ref{tab:continual-4to8}).

\noindent\begin{minipage}{\linewidth}
  \centering
  \small
  \setlength{\tabcolsep}{1pt}
  \captionsetup{type=table}
  \caption{Task completion (\%) before and after expansion from four to eight tasks. We use a separate offline baseline and 10 trials per task. $\Delta$ is the change in percentage points.}
  \label{tab:continual-4to8}
  \begin{minipage}[t]{0.473\linewidth}
    \centering
    \begin{tabular*}{\linewidth}{@{\extracolsep{\fill}}l ccc@{}}
      \toprule
      Original task & Before & After & $\Delta$ (pp) \\
      \midrule
      (a) Fold Towel & 80 & 70 & $-10$ \\
      (b) Stack Bowls & 80 & 70 & $-10$ \\
      (c) Put in Pen Container & 90 & 100 & $+10$ \\
      (d) Bag Tabletop Objects & 100 & 100 & $0$ \\
      \midrule
      \textbf{Mean} & \textbf{87.5} & \textbf{85} & $\boldsymbol{-2.5}$ \\
      \bottomrule
    \end{tabular*}
  \end{minipage}\hfill
  \begin{minipage}[t]{0.502\linewidth}
    \centering
    \begin{tabular*}{\linewidth}{@{\extracolsep{\fill}}l c@{}}
      \toprule
      Added task & After \\
      \midrule
      (e) Place a Spoon in the Drawer and Close It & 90 \\
      (f) Tie a Knot & 90 \\
      (g) Pack Backpack \& Zip & 70 \\
      (h) Pack Eggs and Close the Carton & 60 \\
      \midrule
      \textbf{Mean} & \textbf{77.5} \\
      \bottomrule
    \end{tabular*}
  \end{minipage}
\end{minipage}\par

\subsection{System Scalability and Reliability}
\label{sec:exp-cluster}

\noindent\begin{minipage}{\linewidth}
  \centering
  \includegraphics[width=\linewidth]{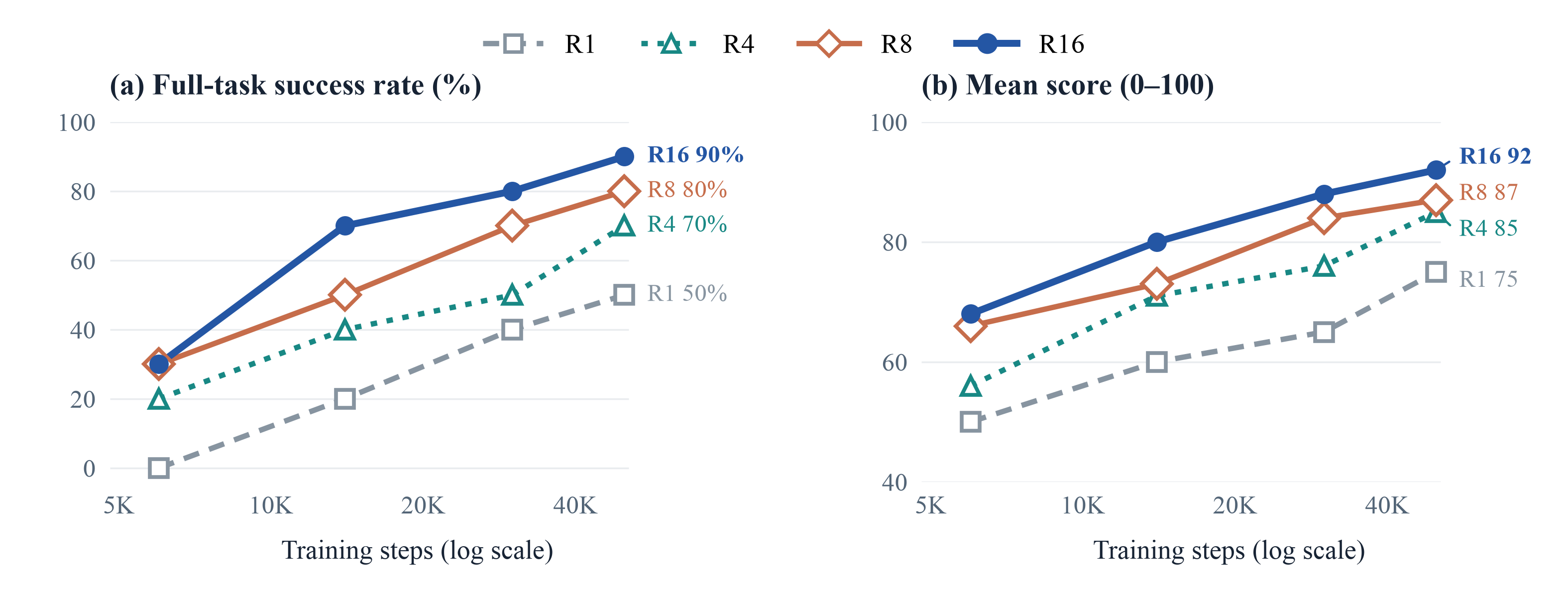}
  \captionof{figure}{Full-task success rate (a) and mean score (b) on \emph{Retrieve and Open a Book} with 1, 4, 8, and 16 robots. Each point summarizes 10 trials. Success requires a score of 100.}
  \label{fig:fleet-learning-performance}
\end{minipage}

\paragraph{Learning Performance with 1--16 Robots.}
We compare four \robotname configurations at matched numbers of training updates. Elapsed time and total robot-hours may differ across configurations. In Figure~\ref{fig:fleet-learning-performance}, R8 and R16 both start at 30\% success. R16 leads all other configurations on both metrics at each subsequent checkpoint. At the final checkpoint, R16 reaches 90\% success and a mean score of 92, compared with 80\% and 87 for R8.

\paragraph{Cloud Resource Partitioning.}
In a cloud stress test, we split 16 NVIDIA H200 GPUs between inference and training for \dmzero while serving 16 concurrent \arkclient Gateways (Table~\ref{tab:cluster-scaling}). Reducing the number of inference GPUs from five to one raises training throughput from 97.06 to 131.95 samples/s, while median end-to-end client latency rises from 0.229 to 1.807\,s. Median inference time per worker remains near 113\,ms across all four configurations. Appendix~\ref{app:training-cfg} details the benchmark setup.

\begin{table}[!htbp]
  \centering
  \footnotesize
  \caption{Training throughput and client latency with 16 NVIDIA H200 GPUs, 32 samples per Learner GPU, and 16 concurrent remote \arkclient Gateways. All times are medians.}
  \label{tab:cluster-scaling}
  \begin{tabular*}{\linewidth}{@{\extracolsep{\fill}}c c c c c c c@{}}
    \toprule
    \shortstack{Rollout\\GPUs} & \shortstack{Learner\\GPUs} & \shortstack{Global\\batch} & \shortstack{Training step\\(s)} & \shortstack{Throughput\\(samples/s)} & \shortstack{Inference\\compute (s)} & \shortstack{Client\\E2E (s)} \\
    \midrule
    5 & 11 & 352 & 3.562 & 97.06 & 0.113 & \textbf{0.229} \\
    4 & 12 & 384 & 3.563 & 105.98 & 0.113 & 0.290 \\
    2 & 14 & 448 & 3.583 & 122.82 & 0.113 & 0.905 \\
    1 & 15 & 480 & 3.578 & \textbf{131.95} & 0.113 & 1.807 \\
    \bottomrule
  \end{tabular*}
\end{table}

\paragraph{Fault Recovery and Dynamic Hot-Plug.}
In a test with 16 remote Gateways, we stop and restart four Gateways in sequence, keeping each offline for 45\,s. Cloud training continues uninterrupted for all 200 steps. Mean step time is 1.654\,s, compared with 1.653\,s in the fault-free run. In a separate test, two standby Gateways join without interrupting training. Appendix~\ref{app:system-benchmarks} reports the test protocols, a long-run training trace, and subsystem benchmarks.

\section{Related Work}
\label{sec:related}

\paragraph{Interactive Robot Learning.}
Interactive robot learning depends on when operators intervene and how their corrections inform policy updates. HG-DAgger~\citep{kelly2019hgdagger} supports operator-initiated takeover, ThriftyDAgger~\citep{hoque2022thriftydagger} allocates a limited supervision budget using novelty and risk, and Sirius~\citep{liu2023sirius} gives human corrections greater weight during training. Fleet-DAgger~\citep{hoque2023fleetdagger} extends interactive learning to fleets that share a limited pool of human supervisors. SERL~\citep{luo2024serl} supports online reinforcement learning on physical robots, while HIL-SERL~\citep{luo2025hilserl} incorporates human corrections into that learning loop. RECAP~\citep{amin2025recap} conditions the policy on estimated advantages, while \ark uses clip-level quality labels assigned by operators.

\paragraph{Fleet-Scale Learning and Infrastructure.}
Learning from a fleet requires coordinating data collection across robots with updates to a shared policy. In simulation, IMPALA~\citep{espeholt2018impala} and SEED RL~\citep{espeholt2020seedrl} separate data collection from policy optimization so that actors and learners operate concurrently. On physical robots, AutoRT~\citep{ahn2024autort} coordinates fleet task assignment and data collection. Learning While Deploying (LWD,~\citealp{wang2026lwd}) and Collective Experience Learning (CEL,~\citealp{yu2026cel}) both improve policies from shared fleet experience. LWD applies offline-to-online reinforcement learning to autonomous rollouts and human corrections, whereas CEL retrieves relevant successful trajectory segments in response to failures. USER~\citep{zang2026user} supports asynchronous learning across robots through a common hardware interface and persistent replay. \ark likewise updates policies while robots operate. Its local Gateways retain control authority and record intervention boundaries and clip-level quality labels. Cloud learners mix the resulting experience with offline demonstrations under per-task sampling quotas.

\paragraph{Generalist and Cross-Robot Learning.}
Generalist policies draw on experience across tasks, environments, and robot embodiments. RoboCat~\citep{bousmalis2024robocat} adapts to new tasks and robots through iterative fine-tuning and self-generated experience. Open X-Embodiment~\citep{openx2024rtx} pools data across robot platforms, while DROID~\citep{khazatsky2024droid} captures demonstrations in diverse real-world settings. In this work, we use shared experience to adapt pretrained vision--language--action policies, including \pizero~\citep{intelligence2025pi05} and \dmzero~\citep{dexmal2026dm05}, during deployment. We evaluate transfer between robots of the same embodiment with both models. In a separate experiment, we examine how adding tasks affects performance on earlier tasks.

\section{Limitations and Broader Impact}
\label{sec:limitations}

\paragraph{Dependence on Operator Expertise.}
Although \ark reduces operator collection time, policy performance remains sensitive to the quality of human supervision. In practice, differences in intervention timing, teleoperation proficiency, and corrective demonstrations can lead to substantial variation in final policy performance across operators. Reducing this dependence on operator expertise remains an important challenge for scaling real-world post-training.

\paragraph{Generalization and Continual Learning.}
Our real-world evaluation is limited to \robotname robots. Although policies transfer across robots with different camera configurations, transfer across embodiments remains untested. Generalization to unseen objects is evaluated qualitatively, with failures observed in grasping and bagging unfamiliar items. Our continual learning experiments cover a single expansion from four to eight tasks. Retaining previously acquired skills over longer sequences of task additions remains an open question.

\paragraph{Broader Impact.}
\ark can reduce the time and human effort required for real-robot post-training by sharing experience across robots and incorporating human corrections during deployment. Shared policy updates may also propagate undesirable behaviors across a fleet. Responsible deployment requires policy validation, human oversight, and appropriate safeguards for the collection and storage of visual observations and operator demonstrations.

\section{Conclusion}
\label{sec:conclusion}

We presented \ark, an asynchronous system for post-training robot policies during deployment. Each robot retains local control while cloud learners update policies using autonomous rollouts and human corrections from across the fleet.
On \robotname robots, \dmzero policies post-trained with \ark achieved 93.1\% mean autonomous success across 16 manipulation tasks. In a three-task comparison, \ark ran data collection and training concurrently within a fixed budget of 4.0\,h per task. Iterative SFT + HG-DAgger took 15.5--33.0\,h per task and required twice as much operator collection time.
A shared policy achieved 81.25\% mean success across four tasks on a held-out robot of the same embodiment. In a separate experiment, the mean completion rate on the original four tasks fell from 87.5\% to 85\% after we added four new tasks. Two priorities for future work are to reduce reliance on operator expertise and to preserve earlier skills as robots learn new tasks.

\phantomsection
\section*{Authors and Contributions}
\addcontentsline{toc}{section}{Authors and Contributions}
\begingroup
\small
\renewcommand{\arraystretch}{1.13}
\noindent\begin{tabularx}{\linewidth}{@{}>{\bfseries}l@{\hspace{0.9em}}>{\raggedright\arraybackslash}X@{}}
Core Contributors & Long~Yang, Xiaohang~Shi, Xianchi~Deng, Chao~Wang, Siyu~Zhang, Biao~Wang \\
Contributors & Zhiyu~Duan, Ze~Yu, Botao~Liu, Kangjun~Guo, Jie~Zhao, Kai~Liu \\
Project Lead & Bin~Xie \\
Principal Investigator & Tiancai~Wang
\end{tabularx}
\endgroup

\bibliographystyle{abbrvnat}
\bibliography{main}

@inproceedings{kelly2019hgdagger,
  title     = {{HG-DAgger}: Interactive Imitation Learning with Human Experts},
  author    = {Kelly, Michael and Sidrane, Chelsea and Driggs-Campbell, Katherine and Kochenderfer, Mykel J.},
  booktitle = {IEEE International Conference on Robotics and Automation (ICRA)},
  pages     = {8077--8083},
  year      = {2019}
}

@inproceedings{hoque2022thriftydagger,
  title     = {{ThriftyDAgger}: Budget-Aware Novelty and Risk Gating for Interactive Imitation Learning},
  author    = {Hoque, Ryan and Balakrishna, Ashwin and Novoseller, Ellen and Wilcox, Albert and Brown, Daniel S. and Goldberg, Ken},
  booktitle = {Proceedings of the Conference on Robot Learning (CoRL)},
  volume    = {164},
  pages     = {598--608},
  year      = {2022}
}

@inproceedings{hoque2023fleetdagger,
  title     = {{Fleet-DAgger}: Interactive Robot Fleet Learning with Scalable Human Supervision},
  author    = {Hoque, Ryan and Chen, Lawrence Yunliang and Sharma, Satvik and Dharmarajan, Karthik and Thananjeyan, Brijen and Abbeel, Pieter and Goldberg, Ken},
  booktitle = {Proceedings of the Conference on Robot Learning (CoRL)},
  volume    = {205},
  pages     = {368--380},
  year      = {2023}
}

@inproceedings{liu2023sirius,
  title     = {Robot Learning on the Job: Human-in-the-Loop Autonomy and Learning During Deployment},
  author    = {Liu, Huihan and Nasiriany, Soroush and Zhang, Lance and Bao, Zhiyao and Zhu, Yuke},
  booktitle = {Robotics: Science and Systems (RSS)},
  year      = {2023}
}

@inproceedings{luo2024serl,
  title     = {{SERL}: A Software Suite for Sample-Efficient Robotic Reinforcement Learning},
  author    = {Luo, Jianlan and Hu, Zheyuan and Xu, Charles and Tan, You Liang and Berg, Jacob and Sharma, Archit and Schaal, Stefan and Finn, Chelsea and Gupta, Abhishek and Levine, Sergey},
  booktitle = {IEEE International Conference on Robotics and Automation (ICRA)},
  pages     = {16961--16969},
  year      = {2024}
}

@article{luo2025hilserl,
  title   = {Precise and Dexterous Robotic Manipulation via Human-in-the-Loop Reinforcement Learning},
  author  = {Luo, Jianlan and Xu, Charles and Wu, Jeffrey and Levine, Sergey},
  journal = {Science Robotics},
  volume  = {10},
  number  = {105},
  pages   = {eads5033},
  year    = {2025}
}

@article{ahn2024autort,
  title   = {{AutoRT}: Embodied Foundation Models for Large Scale Orchestration of Robotic Agents},
  author  = {Ahn, Michael and Dwibedi, Debidatta and Finn, Chelsea and Gonzalez Arenas, Montse and Gopalakrishnan, Keerthana and Hausman, Karol and Ichter, Brian and Irpan, Alex and Joshi, Nikhil and Julian, Ryan and others},
  journal = {arXiv preprint arXiv:2401.12963},
  year    = {2024}
}

@article{zang2026user,
  title   = {{USER}: A Unified and Extensible System for Online Real-World Policy Learning in Embodied {AI}},
  author  = {Zang, Hongzhi and Yu, Shu'ang and Lin, Hao and Zhou, Tianxing and Huang, Zefang and Guo, Zhen and Xu, Xin and Sheng, Yuze and Zhou, Jiakai and Zhang, Shizhe and Gao, Feng and Tang, Wenhao and Yue, Yufeng and Zhang, Quanlu and Chen, Xinlei and Yu, Chao and Wang, Yu},
  journal = {arXiv preprint arXiv:2602.07837},
  year    = {2026}
}

@article{wang2026lwd,
  title   = {Learning While Deploying: Fleet-Scale Reinforcement Learning for Generalist Robot Policies},
  author  = {Wang, Yi and Li, Xinchen and Xie, Pengwei and Yang, Pu and Nie, Buqing and Cai, Yunuo and Zhang, Qinglin and Qu, Chendi and Wu, Jeffrey and Song, Jianheng and Ren, Xinlin and Huang, Jingshun and Pan, Mingjie and Feng, Siyuan and Chen, Zhi and Luo, Jianlan},
  journal = {arXiv preprint arXiv:2605.00416},
  year    = {2026}
}

@article{yu2026cel,
  title   = {Learning from Fleet Experience: Collective Experience Learning Across 96 Robots},
  author  = {Yu, Chao and Yu, Shu'ang and Lin, Hao and Zang, Hongzhi and Yan, Yuxiang and Jiang, Chenxi and Guo, Zhen and Li, Chuankang and Chen, Yihao and Xu, Xin and others},
  journal = {arXiv preprint arXiv:2610.25736},
  year    = {2026}
}

@inproceedings{espeholt2018impala,
  title     = {{IMPALA}: Scalable Distributed Deep-{RL} with Importance Weighted Actor-Learner Architectures},
  author    = {Espeholt, Lasse and Soyer, Hubert and Munos, Remi and Simonyan, Karen and Mnih, Vlad and Ward, Tom and Doron, Yotam and Firoiu, Vlad and Harley, Tim and Dunning, Iain and Legg, Shane and Kavukcuoglu, Koray},
  booktitle = {International Conference on Machine Learning (ICML)},
  volume    = {80},
  pages     = {1407--1416},
  year      = {2018}
}

@inproceedings{espeholt2020seedrl,
  title     = {{SEED RL}: Scalable and Efficient Deep-{RL} with Accelerated Central Inference},
  author    = {Espeholt, Lasse and Marinier, Rapha{\"e}l and Stanczyk, Piotr and Wang, Ke and Michalski, Marcin},
  booktitle = {International Conference on Learning Representations (ICLR)},
  year      = {2020}
}

@inproceedings{black2025rtc,
  title     = {Real-Time Execution of Action Chunking Flow Policies},
  author    = {Black, Kevin and Galliker, Manuel Y. and Levine, Sergey},
  booktitle = {Advances in Neural Information Processing Systems (NeurIPS)},
  volume    = {38},
  year      = {2025}
}

@article{ho2022cfg,
  title   = {Classifier-Free Diffusion Guidance},
  author  = {Ho, Jonathan and Salimans, Tim},
  journal = {arXiv preprint arXiv:2207.12598},
  year    = {2022}
}

@inproceedings{lipman2023flowmatching,
  title     = {Flow Matching for Generative Modeling},
  author    = {Lipman, Yaron and Chen, Ricky T. Q. and Ben-Hamu, Heli and Nickel, Maximilian and Le, Matthew},
  booktitle = {International Conference on Learning Representations (ICLR)},
  year      = {2023}
}

@article{zhao2023fsdp,
  title   = {{PyTorch FSDP}: Experiences on Scaling Fully Sharded Data Parallel},
  author  = {Zhao, Yanli and Gu, Andrew and Varma, Rohan and Luo, Liang and Huang, Chien-Chin and Xu, Min and Wright, Less and Shojanazeri, Hamid and Ott, Myle and Shleifer, Sam and Desmaison, Alban and Balioglu, Can and Damania, Pritam and Nguyen, Bernard and Chauhan, Geeta and Hao, Yuchen and Mathews, Ajit and Li, Shen},
  journal = {Proceedings of the VLDB Endowment},
  volume  = {16},
  number  = {12},
  pages   = {3848--3860},
  year    = {2023}
}

@inproceedings{tillet2019triton,
  title     = {{Triton}: An Intermediate Language and Compiler for Tiled Neural Network Computations},
  author    = {Tillet, Philippe and Kung, H. T. and Cox, David},
  booktitle = {Proceedings of the 3rd ACM SIGPLAN International Workshop on Machine Learning and Programming Languages (MAPL)},
  pages     = {10--19},
  year      = {2019}
}

@article{wilks1941tolerance,
  title   = {Determination of Sample Sizes for Setting Tolerance Limits},
  author  = {Wilks, Samuel S.},
  journal = {The Annals of Mathematical Statistics},
  volume  = {12},
  number  = {1},
  pages   = {91--96},
  year    = {1941}
}

@article{bousmalis2024robocat,
  title   = {{RoboCat}: A Self-Improving Generalist Agent for Robotic Manipulation},
  author  = {Bousmalis, Konstantinos and Vezzani, Giulia and Rao, Dushyant and Devin, Coline Manon and Lee, Alex X. and Bauza Villalonga, Maria and Davchev, Todor and Zhou, Yuxiang and Gupta, Agrim and Raju, Akhil and others},
  journal = {Transactions on Machine Learning Research (TMLR)},
  year    = {2024}
}

@inproceedings{openx2024rtx,
  title     = {{Open X-Embodiment}: Robotic Learning Datasets and {RT-X} Models},
  author    = {{Open X-Embodiment Collaboration} and O'Neill, Abby and Rehman, Abdul and Maddukuri, Abhiram and Gupta, Abhishek and Padalkar, Abhishek and others},
  booktitle = {IEEE International Conference on Robotics and Automation (ICRA)},
  pages     = {6892--6903},
  year      = {2024}
}

@inproceedings{khazatsky2024droid,
  title     = {{DROID}: A Large-Scale In-The-Wild Robot Manipulation Dataset},
  author    = {Khazatsky, Alexander and Pertsch, Karl and Nair, Suraj and Balakrishna, Ashwin and Dasari, Sudeep and Karamcheti, Siddharth and Nasiriany, Soroush and Srirama, Mohan Kumar and Chen, Lawrence Yunliang and Ellis, Kirsty and others},
  booktitle = {Robotics: Science and Systems (RSS)},
  year      = {2024}
}

@inproceedings{intelligence2025pi05,
  title     = {{$\pi_{0.5}$}: A Vision-Language-Action Model with Open-World Generalization},
  author    = {Black, Kevin and Brown, Noah and Darpinian, James and Dhabalia, Karan and Driess, Danny and Esmail, Adnan and Equi, Michael Robert and Finn, Chelsea and Fusai, Niccolo and Galliker, Manuel Y. and others},
  booktitle = {Proceedings of the Conference on Robot Learning (CoRL)},
  volume    = {305},
  pages     = {17--40},
  year      = {2025}
}

@misc{dexmal2026dm05,
  title        = {{DM0.5}: An Open-World Vision-Language-Action Foundation Model},
  author       = {{Dexmal}},
  year         = {2026},
  howpublished = {\url{https://www.dexmal.com/models/dm0.5}}
}

@article{yakefu2025robochallenge,
  title   = {{RoboChallenge}: Large-Scale Real-Robot Evaluation of Embodied Policies},
  author  = {Yakefu, Adina and Xie, Bin and Xu, Chongyang and Zhang, Enwen and Zhou, Erjin and Jia, Fan and Yang, Haitao and Fan, Haoqiang and Zhang, Haowei and Peng, Hongyang and others},
  journal = {arXiv preprint arXiv:2510.17950},
  year    = {2025}
}

@article{amin2025recap,
  title   = {{$\pi^{*}_{0.6}$}: a {VLA} That Learns From Experience},
  author  = {Amin, Ali and Aniceto, Raichelle and Balakrishna, Ashwin and Black, Kevin and Conley, Ken and Connors, Grace and Darpinian, James and Dhabalia, Karan and DiCarlo, Jared and Driess, Danny and others},
  journal = {arXiv preprint arXiv:2511.14759},
  year    = {2025}
}

@misc{robochallenge2026table30v2,
  title        = {{Table30 V2}: Evaluating Generalized Models by Real Robots at Scale},
  author       = {{RoboChallenge Dexmal Team}},
  year         = {2026},
  howpublished = {\url{https://robochallenge.ai/robochallenge_techreport_V2.pdf}}
}

\clearpage
\appendix
\section{RoboChallenge Table30 V2 Task Definitions and Scoring Rubrics}
\label{app:tasks}

Each RoboChallenge Table30 V2 task reported in Table~\ref{tab:real-world-tasks} is evaluated on a 10-point milestone scale following the official benchmark specification. Table~\ref{tab:app-robochallenge} lists the exact task descriptions and scoring rubrics for all 10 evaluated \robotname tasks.

\begin{table}[!htbp]
  \centering
  \footnotesize
  \renewcommand{\arraystretch}{1.08}
  \setlength{\tabcolsep}{4pt}
  \caption{Official task definitions and 10-point scoring rubrics for all 10 evaluated RoboChallenge Table30 V2 tasks.}
  \label{tab:app-robochallenge}
  \begin{tabularx}{\linewidth}{>{\raggedright\arraybackslash}p{2.7cm} >{\raggedright\arraybackslash}p{4.3cm} X}
    \toprule
    Task Name & Task Description & Scoring Rubric (10.0 pts total) \\
    \midrule
    Stack Bowls & Place the blue bowl into the beige bowl, then place the green bowl into the blue bowl. & 5.0 pts: blue bowl into beige bowl; 5.0 pts: green bowl into blue bowl. \\[2pt]
    Place Objects into Desk Drawer & Open the drawer, place the bottle opener inside, and close the drawer. & 3.0 pts: open drawer stably; 4.0 pts: place bottle opener inside; 3.0 pts: close drawer. \\[2pt]
    Put the Shoes Back & Match the two pairs of shoes on the table and place them onto the shoe rack. & Per pair (2$\times$): 3.0 pts identify and pick up matching pair; 1.0 pt place first shoe on rack; 1.0 pt place second shoe on rack. \\[2pt]
    Hold the Tray with Both Hands & Place the ping-pong ball onto the small tray without dropping it, then lift and stack the small tray onto the large tray. & 2.0 pts: pick up small tray and place near center-front; 4.0 pts: place ball onto small tray without dropping; 4.0 pts: move small tray onto large tray with ball stable. \\[2pt]
    Tie a Knot & Grasp one end of the string with each hand, cross them, tie a square knot, and tighten it. & 3.0 pts: grasp both ends and cross into loop; 3.0 pts: form knot correctly; 3.0 pts: tighten knot; 1.0 pt: place tied string back on table. \\[2pt]
    Fold the Clothes & Fold the T-shirt neatly and place it in the upper-left corner of the table. & 2.0 pts: pick up and spread flat; 1.0 pt each: fold each sleeve inward and flatten; 3.0 pts: fold shoulder section upward with both arms and flatten; 2.0 pts: fold right side to left and flatten; 1.0 pt: place in upper-left corner. \\[2pt]
    Untie the Shoelaces & Remove the shoelace from the shoe and place it on the table. & 2.0 pts: grasp and stabilize the shoe; 6.0 pts: remove the entire shoelace from the shoe; 2.0 pts: place the shoelace and shoe back on the table. \\[2pt]
    Tidy Up the Makeup Table & Place brushes, eyeliner, and mascara into the makeup cup, and lotion and sunscreen into the makeup bag. & 2.0 pts $\times$ 5: pick up each cosmetic item and place it into the correct organizer. \\[2pt]
    Put in Pen Container & Pick up the pens on the table and place them into the pen holder one by one. & 2.0 pts $\times$ 5: pick up one pen and insert it accurately into the pen holder. \\[2pt]
    Sweep the Trash & Hold the broom with one gripper and the dustpan with the other, then sweep all trash on the table into the dustpan. & 2.0 pts: pick up broom; 2.0 pts: pick up dustpan; 4.0 pts: sweep all trash into dustpan; 1.0 pt: return broom to holder; 1.0 pt: return dustpan to table. \\
    \bottomrule
  \end{tabularx}
\end{table}

\Needspace{20\baselineskip}
\section{Data Collection Statistics}
\label{app:collection-statistics}
Table~\ref{tab:collection-statistics} reports offline collection rates and Full \ark collection counts for the tasks in Table~\ref{tab:workflow-comparison}. Operator collection time is 4.0\,h per task for offline SFT and Full \ark and 8.0\,h per task for iterative SFT + HG-DAgger. Offline collection times include resets and failed attempts. Online intervention clips may come from within episodes already counted in the table.

\begin{table}[!htbp]
  \centering
  \footnotesize
  \setlength{\tabcolsep}{3pt}
  \caption{Collection counts and measured mean durations for the three workflow tasks. $^*$Less experienced operator.}
  \label{tab:collection-statistics}
  \begin{tabular*}{\linewidth}{@{\extracolsep{\fill}}l cc cc cc@{}}
    \toprule
    & \multicolumn{2}{c}{Offline SFT} & \multicolumn{2}{c}{Offline HG-DAgger} & \multicolumn{2}{c}{Full \ark} \\
    \cmidrule(lr){2-3}\cmidrule(lr){4-5}\cmidrule(lr){6-7}
    Task & Episodes & \shortstack{Mean\\(s/episode)} & Clips & \shortstack{Mean\\(s/clip)} & Episodes & \shortstack{Intervention\\clips} \\
    \midrule
    Put in Pen Container & 85 & 169.4 & 53 & 271.7 & 48 & 49 \\
    Hold the Tray with Both Hands & 119 & 121.0 & 63 & 228.6 & 126 & 66 \\
    Untie the Shoelaces$^*$ & 27 & 533.3 & 34 & 423.5 & 29 & 5 \\
    \bottomrule
  \end{tabular*}
\end{table}
\FloatBarrier

\begin{table}[!htbp]
  \centering
  \footnotesize
  \caption{Per-robot data for the separate four-robot \pizero bagging experiment in Section~\ref{sec:exp-generalization}.}
  \label{tab:bagging-data}
  \begin{tabular*}{\linewidth}{@{\extracolsep{\fill}}l cc@{}}
    \toprule
    Robot & Trajectories & Valid Samples \\
    \midrule
    N5-058 & 109 & 139,488 \\
    N5-065 & 154 & 107,682 \\
    N5-095 & 103 & 140,116 \\
    N5-178 & 101 & 97,005 \\
    \midrule
    \textbf{Total} & \textbf{467} & \textbf{484,291} \\
    \bottomrule
  \end{tabular*}
\end{table}
\FloatBarrier

\section{\dmzero Training and Benchmark Configuration}
\label{app:training-cfg}

Table~\ref{tab:app-dm05-cfg} summarizes the default \dmzero training, synchronization, and steady-state measurement hyperparameters used across the real-world and cloud scaling experiments in Section~\ref{sec:experiments}.

\begin{table}[!htbp]
  \centering
  \footnotesize
  \renewcommand{\arraystretch}{1.08}
  \setlength{\tabcolsep}{8pt}
  \caption{Default \dmzero training, inference, and cloud benchmark hyperparameters.}
  \label{tab:app-dm05-cfg}
  \begin{tabularx}{\linewidth}{>{\raggedright\arraybackslash}p{4.2cm} X}
    \toprule
    Parameter & Default Setting \\
    \midrule
    Pretrained Backbone & \dmzero (4.49B, excluding the shared token embedding matrix) \\
    Precision & BF16 compute, FP32 master weights \\
    Optimizer \& Learning Rate & AdamW, $\text{lr} = 1.0 \times 10^{-5}$ (typical range $1.0\text{--}2.5 \times 10^{-5}$) \\
    Distributed Strategy & FSDP (\texttt{NO\_SHARD}), bucketed NCCL weight sync every 30--100 learner steps \\
    Micro-Batch Size (MBS) & 4--32 per Learner GPU (peak H200 throughput at $\text{MBS}=32$ with selective gradient checkpointing; Tables~\ref{tab:app-h200-sweep}--\ref{tab:app-h200-ckpt}) \\
    Visual Input \& Control & 3 synchronized RGB cameras ($448 \times 448$); 30\,Hz control frequency with static-frame filtering \\
    Action Horizon \& Solver & Horizon $H = 30\text{--}50$ steps; Euler-5 / Euler-10 flow-matching denoising \\
    Edge RTC Parameters & $p = 0.01$, $c = 0.95$, sliding window $W = 300$, margin $m = 1$, $d_{\max} \in [6, 10]$ \\
    Quality Conditioning \& CFG & Binary or 4-level clip grades; quality suffix dropout $0.3$; CFG scale $\beta = 2.0$ (targeting highest/positive grade) \\
    Replay Mixing & Task-balanced quotas with configurable offline/online source ratios and recency-weighted sampling \\
    Benchmark Measurement Window & Steady-state after 10 warmup steps (200\,ms hardware telemetry window) \\
    \bottomrule
  \end{tabularx}
\end{table}

\paragraph{Cloud GPU Allocation.}
The \dmzero benchmark in Table~\ref{tab:cluster-scaling} runs on two eight-GPU NVIDIA H200 nodes serving 16 remote \arkclient Gateways over TCP. Rollout GPUs perform inference and Learner GPUs update the policy. We use a micro-batch size (MBS) of 32 samples per Learner GPU, which yields the highest measured throughput for each allocation (Table~\ref{tab:app-h200-sweep}). The global batch size is 32 times the number of Learner GPUs. Table~\ref{tab:app-h200-ckpt} gives the checkpointing settings.

\begin{table}[!htbp]
  \centering
  \footnotesize
  \renewcommand{\arraystretch}{1.02}
  \setlength{\tabcolsep}{4.5pt}
  \caption{Full 16-GPU NVIDIA H200 micro-batch size (MBS) sweep across four Rollout--Learner allocations with 16 remote \arkclient Gateways. In Layout, R and A denote Rollout and Learner GPUs. GBS is global batch size.}
  \label{tab:app-h200-sweep}
  \begin{tabular}{@{}l c c c c c c c@{}}
    \toprule
    Layout & MBS & GBS & Learner p50 (s) & Learner P95 (s) & Throughput (samp./s) & Predict p50 (s) & Predict P95 (s) \\
    \midrule
    5R+11A & 4  & 44  & 0.8100 & 1.0350 & 50.79  & 0.1143 & 0.1184 \\
    5R+11A & 8  & 88  & 1.1365 & 1.3762 & 73.68  & 0.1140 & 0.1176 \\
    5R+11A & 16 & 176 & 1.9051 & 2.1961 & 89.29  & 0.1130 & 0.1166 \\
    5R+11A & 32 & 352 & 3.5615 & 3.8268 & 97.06  & 0.1132 & 0.1170 \\
    5R+11A & 64 & 704 & ---    & ---    & OOM    & ---    & ---    \\
    \midrule
    4R+12A & 4  & 48  & 0.8184 & 1.0064 & 55.82  & 0.1142 & 0.1187 \\
    4R+12A & 8  & 96  & 1.1488 & 1.3870 & 79.53  & 0.1139 & 0.1180 \\
    4R+12A & 16 & 192 & 1.9140 & 2.1999 & 97.02  & 0.1134 & 0.1172 \\
    4R+12A & 32 & 384 & 3.5628 & 3.8035 & 105.98 & 0.1134 & 0.1171 \\
    4R+12A & 64 & 768 & ---    & ---    & OOM    & ---    & ---    \\
    \midrule
    2R+14A & 4  & 56  & 0.8212 & 0.9984 & 65.21  & 0.1134 & 0.1177 \\
    2R+14A & 8  & 112 & 1.1561 & 1.4071 & 92.48  & 0.1136 & 0.1179 \\
    2R+14A & 16 & 224 & 1.9166 & 2.1547 & 113.44 & 0.1133 & 0.1173 \\
    2R+14A & 32 & 448 & 3.5830 & 3.8434 & 122.82 & 0.1129 & 0.1168 \\
    2R+14A & 64 & 896 & ---    & ---    & OOM    & ---    & ---    \\
    \midrule
    1R+15A & 4  & 60  & 0.8124 & 1.0342 & 69.49  & 0.1135 & 0.1175 \\
    1R+15A & 8  & 120 & 1.1509 & 1.3924 & 99.35  & 0.1132 & 0.1177 \\
    1R+15A & 16 & 240 & 1.9120 & 2.1788 & 121.05 & 0.1123 & 0.1163 \\
    \textbf{1R+15A} & \textbf{32} & \textbf{480} & \textbf{3.5784} & \textbf{3.8320} & \textbf{131.95} & \textbf{0.1127} & \textbf{0.1168} \\
    1R+15A & 64 & 960 & ---    & ---    & OOM    & ---    & ---    \\
    \bottomrule
  \end{tabular}
\end{table}

\begin{table}[!htbp]
  \centering
  \footnotesize
  \renewcommand{\arraystretch}{1.05}
  \setlength{\tabcolsep}{7pt}
  \caption{Selective gradient checkpointing schedule used across per-GPU micro-batch sizes on NVIDIA H200.}
  \label{tab:app-h200-ckpt}
  \begin{tabular}{@{}c c c c l@{}}
    \toprule
    Per-GPU MBS & Vision Encoder & VLM Language & Action Expert & Result \\
    \midrule
    4  & Off & Off              & Off & All layouts completed \\
    8  & Off & First 17/34 layers & Off & All layouts completed \\
    16 & On  & First 17/34 layers & Off & All layouts completed \\
    32 & On  & All 34 layers    & Off & All layouts completed \\
    64 & On  & All 34 layers    & On  & OOM across all layouts \\
    \bottomrule
  \end{tabular}
\end{table}
\clearpage
\section{System Reliability and Subsystem Benchmarks}
\label{app:system-benchmarks}
\label{sec:exp-micro}
\begingroup\small

\paragraph{Long-Run Training Trace.}
We monitored online post-training of a \pizero policy on \emph{Fold the Clothes} with one Rollout GPU, seven Learner GPUs, and bucketed weight synchronization. The 23.5-hour observation window included 24,000 training steps and a 6.18-hour operator-initiated pause, after which training resumed. Prefetched batches were available at every recorded step, although replay size did not increase during the final 15.36 hours.

\paragraph{Fault Injection and Gateway Hot-Plug.}
Both tests use 16 remote \arkclient Gateways, 54\,ms mean TCP round-trip time, and a lower-MBS configuration averaging about 1.65\,s per step. In a 200-step run, we stop four Gateways at steps 44, 80, 126, and 162, restart each after 45\,s, and record 73 automatic Environment Bridge reconnect events. Cloud training completes all 200 steps without interruption. Mean step time is 1.654\,s versus 1.653\,s in the fault-free run, with P95 of 1.68\,s during fault injection. In a separate test, 16 Environment Bridges start with 14 active and two standby slots. Both standby Gateways join at step 20 without pausing training, which completes all 60 steps. Stopping a newly joined Gateway returns its slot to degraded mode with no crash over the following 20 steps.

\emph{Dispatch Latency.}
We measure warm single-step Gateway dispatch with histories of 1,000 to 300,000 actions. The path includes queue admission, head verification, simulated action execution through an SDK, state observation, and durable atomic commit. Median latency is \textbf{13.06--13.69\,ms}, with P95 of \textbf{13.79--14.38\,ms}. The measurement uses a simulated SDK and excludes physical hardware control.

\emph{Action-Expert Suffix Inference.}
Table~\ref{tab:dm05-accel} isolates \dmzero action-expert denoising suffix compute, excluding vision--language prefix encoding and network round-trip time. On an NVIDIA RTX~4090 with Triton~3.6.0, the test uses a 34-layer suffix, batch size~1, horizon~50, 968 synthetic prefix KV tokens, BF16 storage, and FP32 action projections. Results cover 30 steady-state calls after five warmup calls. Bounded CUDA Graphs and Triton fusions speed up Euler-10 by \textbf{2.92--3.03$\times$} and Euler-5 by \textbf{2.76--2.86$\times$} in standard and RTC ($d=5$) modes. First-call graph capture and Triton compilation take 0.88--2.32\,s and are completed during prewarming before hardware control begins. CUDA-graph-only outputs are bitwise identical to native eager outputs. Triton fusions preserve committed-prefix bytes exactly, with maximum and mean normalized-action differences below $0.0097$ and $0.0008$.

\begin{table}[!htbp]
  \centering
  \footnotesize
  \setlength{\tabcolsep}{6pt}
  \caption{\dmzero action-expert denoising suffix latency on an NVIDIA RTX~4090. Times are median / P95 in milliseconds.}
  \label{tab:dm05-accel}
  \begin{tabular}{l c c c c}
    \toprule
    Solver \& Mode & Native (ms) & CUDA Graphs (ms) & Triton + Graphs (ms) & Speedup \\
    \midrule
    Euler-10 (Standard) & 521.2 / 532.6 & 218.1 / 218.5 & \textbf{171.8 / 173.7} & \textbf{3.03$\times$} \\
    Euler-10 (RTC, $d=5$) & 522.6 / 540.4 & 223.4 / 223.9 & \textbf{178.8 / 180.5} & \textbf{2.92$\times$} \\
    Euler-5 (Standard) & 253.4 / 263.6 & 110.2 / 111.0 & \textbf{88.7 / 89.1} & \textbf{2.86$\times$} \\
    Euler-5 (RTC, $d=5$) & 254.2 / 267.4 & 114.0 / 116.1 & \textbf{92.2 / 92.5} & \textbf{2.76$\times$} \\
    \bottomrule
  \end{tabular}
\end{table}

\emph{Replay Indexing Overhead.}
In an isolated CPU replay probe with batch size 96, 300 interleaved iterations, and all four quality grades enabled, metadata-based quality filtering adds \textbf{0.017--0.020\,ms} ($\approx 1.1\%$) per sampled batch. Sampling time rises from 1.583 to 1.600\,ms at 1,000 trajectories and from 1.795 to 1.815\,ms at 100,000 trajectories. Per-arrival validation takes 13.8--14.1\,$\mu$s and readiness statistics take 6.7\,$\mu$s. Both remain approximately constant over the tested replay sizes.
\endgroup

\end{document}